\documentclass[11pt]{article}
\usepackage[letterpaper,margin=1in]{geometry}
\usepackage{latexsym}
\usepackage[T1]{fontenc}
\usepackage[utf8]{inputenc}
\usepackage{xcolor}
\usepackage{microtype,amsmath,amssymb,booktabs,multirow,pifont,graphicx}
\usepackage{amsthm}
\usepackage[round,authoryear]{natbib}
\usepackage{placeins}
\usepackage{enumitem}
\usepackage{needspace}
\numberwithin{equation}{section}
\theoremstyle{definition}

\usepackage{tikz}\usetikzlibrary{positioning,arrows.meta,calc,fit,backgrounds,decorations.pathreplacing,shapes.misc}\newcommand{\titlemagnifier}
{\tikz[baseline=-0.06em,x=1em,y=1em,line join=round,draw=teal!65!black,line width=.045em]{\path[draw,fill=teal!10] (0,.53)--(.36,.72)--(.72,.53)--(.36,.34)--cycle; \path[draw,fill=teal!5] (0,.53)--(.36,.34)--(.36,-.04)--(0,.15)--cycle; \path[draw,fill=teal!23] (.36,.34)--(.72,.53)--(.72,.15)--(.36,-.04)--cycle;}}
\title{\bfseries\titlemagnifier\ \textbf{\textsc{Glassbox}} for a Black Box: Probing Small LLMs' Internal Signals for Better Verification and Reasoning}

\usepackage{array,colortbl}
\usepackage{threeparttable}
\usepackage{algorithm}
\usepackage[noend]{algpseudocode}
\usepackage{caption}
\usepackage{titletoc}
\usepackage[skins,breakable]{tcolorbox}

\definecolor{tkAcc}{HTML}{28786D}  
\definecolor{tkBg}{HTML}{EEF5F4}
\newtcolorbox{takeaway}[2][Takeaway]{%
  enhanced, unbreakable, frame hidden, colback=tkBg, arc=3pt,
  boxsep=0pt, left=12pt, right=12pt, top=7pt, bottom=8pt,
  fontupper=\normalsize, before skip=10pt plus 2pt, after skip=10pt plus 2pt,
  before upper={\ifdefined\nolinenumbers\nolinenumbers\fi
    \hangindent=25pt\hangafter=-2\relax
    {\color{tkAcc}\footnotesize\textsc{\textls[80]{\MakeLowercase{#1}}}}\newline},
  overlay={%
    \fill[tkAcc] ([xshift=12pt,yshift=-7pt]frame.north west) rectangle ++(18pt,-21pt);
    \node[text=white, font=\rmfamily\scriptsize, anchor=north, inner sep=0pt]
      at ([xshift=21pt,yshift=-9.3pt]frame.north west) {\textsc{\textls[100]{rq}}};
    \node[text=white, font=\rmfamily\normalsize, anchor=north, inner sep=0pt]
      at ([xshift=21pt,yshift=-15pt]frame.north west) {#2};}}
\definecolor{tkRefBg}{HTML}{F5F9FE}
\newtcolorbox{tkbox}{enhanced, unbreakable, colback=tkRefBg, colframe=black, boxrule=0.75pt, arc=4.5pt,
  boxsep=0pt, left=5.4pt, right=5.4pt, top=5.1pt, bottom=5pt, before skip=8pt plus 2pt, after skip=8pt plus 2pt,
  fontupper=\normalsize, before upper={\ifdefined\nolinenumbers\nolinenumbers\fi\hyphenpenalty=10000 \tolerance=3000 \emergencystretch=1.5em}}
\newcommand{\tkhead}[2]{\textit{(#2)} }

\usepackage{float}
\usepackage{booktabs}
\usepackage{multirow}
\usepackage{array}
\usepackage{tabularx}
\usepackage{threeparttable}
\usepackage{makecell}
\usepackage[table]{xcolor}
\newcommand{\tablefont}{\footnotesize}      %
\newcommand{\tablenotefont}{\scriptsize}    %
\usepackage{etoolbox}
\AtBeginEnvironment{table}{\footnotesize}
\AtBeginEnvironment{table*}{\footnotesize}   %

\usepackage{xurl}
\usepackage[colorlinks=true,linkcolor=blue,citecolor=blue,urlcolor=blue]{hyperref}
\author{Mingyu Jin\thanks{These authors contributed equally.} \quad Haoming Wang\footnotemark[1] \quad Jie Cai\footnotemark[1] \quad Woody Gan \quad Hui Shen\\[0.25em]
        Jie Fu \quad Xi Ye \quad Mengnan Du \quad Jesse Thomason \quad Julian McAuley\\[0.65em]
        {\footnotesize UCSD\enspace\textperiodcentered\enspace Georgia Institute of Technology\enspace\textperiodcentered\enspace University of Michigan\enspace\textperiodcentered\enspace University of Alberta\enspace\textperiodcentered\enspace CUHK (SZ)}}
\date{}
\begin{document}
\maketitle
\begin{abstract}

Large language models (LLMs) can produce convincing reasoning traces that lead to incorrect answers.
For black-box LLMs such as GPT, the internal states that may reveal such errors remain inaccessible.
This raises a fundamental question: \textit{can a smaller open-weight white-box model detect an incorrect final answer by reading the reasoning traces?} We introduce \textbf{\textsc{Glassbox}}, 
a verifier that predicts answer correctness from the internal activations of a frozen open-weight reader.
A linear probe uses activations from either the reader's \textit{\textbf{attention heads or its MLP neurons}} to predict whether the closed model's final answer is correct. Across five benchmarks spanning mathematics, law, and medicine, a probe on Qwen3.5-9B's attention heads achieves a mean AUROC of 0.824 for detecting incorrect GPT answers, compared with 0.789 for the strongest baseline, the same model prompted as a judge. We next ask whether a single MLP neuron or attention head can predict final-answer errors and find \textit{\textbf{individual neurons also carry a strong error signal}}. Predictive information is accessible even from a small neuron subset: a probe on five MLP neurons in Llama-3.1-8B-Instruct, selected on AIME, achieves 0.765 AUROC on Omni-MATH without retraining. Finally,
we use \textbf{\textsc{Glassbox}} to weight answers sampled by DeepSeek-V4-Pro by their estimated probability of correctness. Glassbox can also stop sampling once the leading answer is ahead of the runner-up by a preset margin in weighted votes. This matches the 73.8\% accuracy of a five-solution majority vote with just two solutions per problem on average. Code is available at \href{https://github.com/MingyuJ666/InterpReasoning}{\nolinkurl{github.com/MingyuJ666/InterpReasoning}}.

\end{abstract}

\section{Introduction}

Large language models (LLMs) have demonstrated remarkable reasoning capabilities~\citep{team2023gemini,team2024gemma,jaech2024openai,liu2024deepseek,team2025kimi,guo2025deepseek}, including code reasoning~\citep{gu2024cruxeval}, mathematical problem-solving~\citep{zhang2025system,chen2026towards}, and scientific discovery~\citep{gottweis2026accelerating}. 
Despite these capabilities, verifying the correctness of LLM outputs remains challenging.
A plausible reasoning trace can still end in a wrong answer, and this challenge is even greater for closed models, whose internal states are inaccessible.
Prior work monitors chains of thought to detect reward hacking~\citep{baker2025monitoring} and sycophancy~\citep{hu2026realtime}. Even with access to the chain of thought, a monitor can miss signs of misbehavior~\citep{guan2025monitoring, stein2026detecting, zhong2026impossiblebench}. 
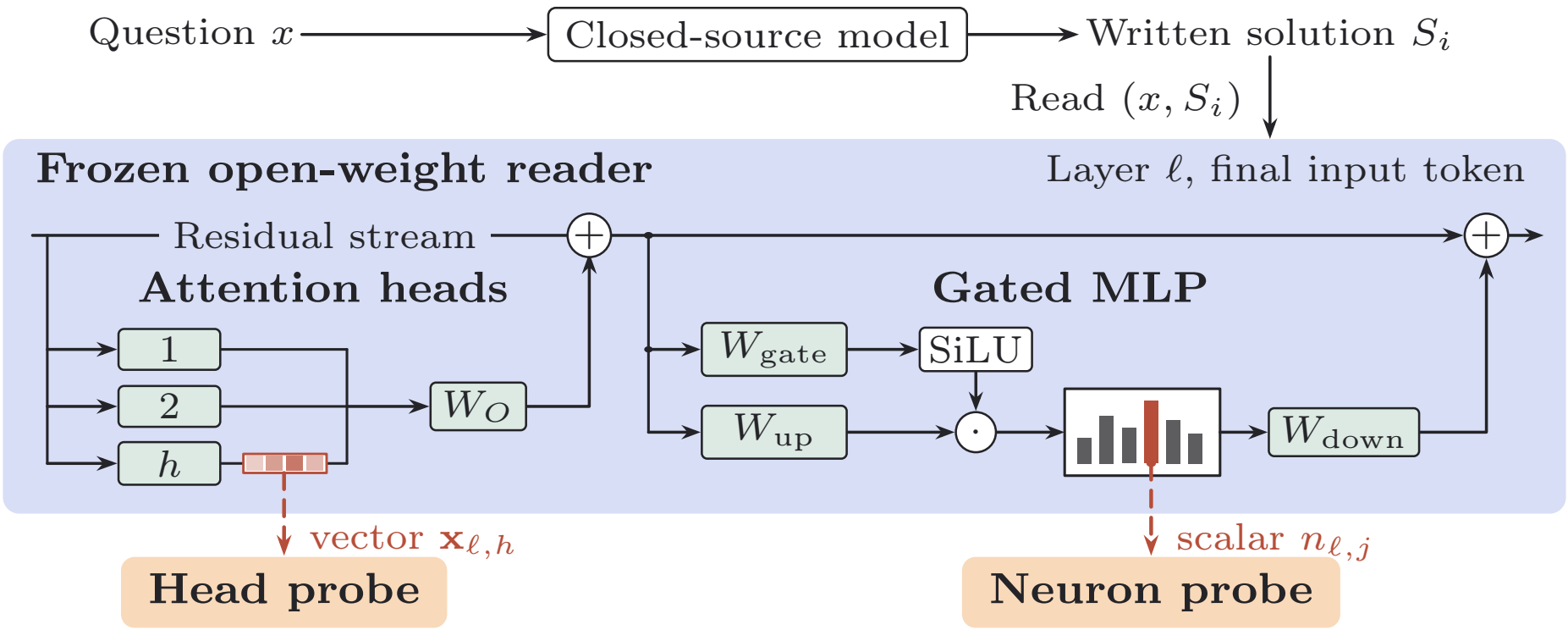
\begin{figure}[htbp]
\centering
\begingroup
\definecolor{miLayer}{HTML}{D8DEF5}%
\definecolor{miSage}{HTML}{DCEAE3}%
\definecolor{miApricot}{HTML}{F8D9BA}%
\definecolor{miRead}{HTML}{B74E39}%
\definecolor{miInk}{HTML}{242428}%
\resizebox{.74\linewidth}{!}{%
\begin{tikzpicture}[x=1.2cm,y=.88cm,draw=miInk,text=miInk,line cap=round,line join=round,
 font=\rmfamily\fontsize{7}{8}\selectfont,
 flow/.style={-{Stealth[length=1.35mm,width=.95mm]},line width=.55pt},
 mlpflow/.style={-{Stealth[length=1.25mm,width=.92mm]},line width=.55pt},
 wire/.style={line width=.48pt},tap/.style={flow,draw=miRead,densely dashed,line width=.7pt},
 op/.style={draw=miInk,fill=miSage,rounded corners=1pt,inner xsep=2.1pt,inner ysep=1.5pt},
 probe/.style={minimum width=1.95cm,minimum height=.38cm,fill=miApricot,rounded corners=2.5pt,inner xsep=5pt,inner ysep=3pt,font=\rmfamily\bfseries\fontsize{7.6}{8.5}\selectfont},
 subhead/.style={font=\rmfamily\bfseries\fontsize{7.7}{8.6}\selectfont,inner sep=0pt},
 smalltext/.style={font=\rmfamily\fontsize{7}{8}\selectfont,inner sep=1pt}]
\node[inner sep=1pt] (q) at (1.02,0) {Question $x$};
\node[draw=miInk,rounded corners=1.4pt,inner xsep=3pt,inner ysep=2.5pt] (g) at (4.08,0) {Closed-source model};
\node[inner sep=1pt] (s) at (6.85,0) {Written solution $S_i$};
\draw[flow] (q)--(g);
\draw[flow] (g)--(s);
\fill[miLayer,rounded corners=3pt] (0,-.77) rectangle (8.45,-3.53);
\node[subhead,anchor=west] at (.17,-1.01) {Frozen open-weight reader};
\node[smalltext,anchor=east] at (8.27,-1.01) {Layer $\ell$, final input token};
\draw[flow] (s.south)--(6.85,-.77);
\node[smalltext,anchor=east] at (6.74,-.49) {Read $(x,S_i)$};
\node[draw,circle,fill=white,inner sep=0pt,minimum size=.26cm] (mlpsum) at (8.02,-1.48) {$+$};
\draw[flow] (.16,-1.48)--(mlpsum.west);
\draw[mlpflow] (mlpsum.east)--(8.33,-1.48);
\node[smalltext,fill=miLayer,inner xsep=2.5pt] at (1.74,-1.48) {Residual stream};
\node[subhead] at (1.73,-1.86) {Attention heads};
\node[subhead] at (5.77,-1.86) {Gated MLP};
\draw[wire] (.24,-1.48)--(.24,-3.16);
\node[op,minimum width=.66cm] (h1) at (.90,-2.32) {1};
\node[op,minimum width=.66cm] (h2) at (.90,-2.74) {2};
\node[op,minimum width=.66cm] (hh) at (.90,-3.16) {$h$};
\foreach \head in {h1,h2,hh} {
 \draw[flow] (.24,0 |- \head)--(\head.west);
 \draw[wire] (\head.east)--(1.86,0 |- \head);
}
\draw[wire] (1.86,-2.32)--(1.86,-3.16);
\node[op] (wo) at (2.57,-2.74) {$W_O$};
\draw[flow] (1.86,-2.74)--(wo.west);
\draw[flow] (wo.east)--(3.17,-2.74)--(3.17,-1.61);
\node[draw,circle,fill=white,inner sep=0pt,minimum size=.26cm] at (3.17,-1.48) {$+$};
\coordinate (mlpinput) at (3.49,-1.48);
\node[op,minimum width=.94cm] (gate) at (4.17,-2.32) {$W_{\rm gate}$};
\node[op,minimum width=.94cm] (up) at (4.17,-2.93) {$W_{\rm up}$};
\node[draw=miInk,fill=white,rounded corners=1pt,inner sep=1.6pt] (silu) at (5.26,-2.32) {SiLU};
\node[draw,circle,fill=white,inner sep=0pt,minimum size=.26cm] (mul) at (5.26,-2.93) {$\cdot$};
\draw[wire] (mlpinput)--(mlpinput |- up.west);
\fill[miInk] (mlpinput) circle (.025);
\fill[miInk] (mlpinput |- gate.west) circle (.023);
\draw[mlpflow] (mlpinput |- gate.west)--(gate.west);
\draw[mlpflow] (mlpinput |- up.west)--(up.west);
\draw[mlpflow] (gate.east)--(silu.west);
\draw[mlpflow] (silu.south)--(mul.north);
\draw[mlpflow] (up.east)--(mul.west);
\begin{scope}[shift={(6.16,-2.93)}]
  \coordinate (activationwest) at (-.42,0);
  \coordinate (activationeast) at (.42,0);
  \coordinate (selectedneuron) at (.0475,-.23);
  \draw[draw=miInk,fill=white,line width=.48pt] (-.42,-.32) rectangle (.42,.32);
  \foreach \x/\v in {-.35/.19,-.23/.35,-.11/.26,.13/.32,.25/.22}
    \fill[miInk!74] (\x,-.23) rectangle ++(.075,\v);
  \fill[miRead] (.01,-.23) rectangle ++(.075,.46);
\end{scope}
\draw[mlpflow] (mul.east)--(activationwest);
\node[op] (down) at (7.25,-2.93) {$W_{\rm down}$};
\draw[mlpflow] (activationeast)--(down.west);
\draw[flow] (down.east)-|(mlpsum.south);
\node[probe] (hp) at (1.52,-4.11) {Head probe};
\node[probe] (np) at (6.2075,-4.11) {Neuron probe};
\draw[draw=miRead,fill=white,line width=.45pt] (1.30,-3.23) rectangle (1.75,-3.09);
\foreach \x/\v in {1.315/28,1.423/55,1.531/76,1.639/40}
 \fill[miRead!\v!white] (\x,-3.215) rectangle ++(.09,.11);
\draw[tap] (1.52,-3.23)--(hp.north);
\fill[miRead] (selectedneuron) circle (.026);
\draw[tap] (selectedneuron)--(np.north);
\node[smalltext,anchor=west,text=miRead] at (1.62,-3.74) {vector $\mathbf{x}_{\ell,h}$};
\node[smalltext,anchor=west,text=miRead] at (6.31,-3.74) {scalar $n_{\ell,j}$};
\end{tikzpicture}%
}
\endgroup
\caption{\textbf{Overview of Glassbox.} 
A frozen open-weight reader processes the question $x$ and the closed-source model's written solution $S_i$.
At the final input token, the head probe reads attention-head output vectors $\mathbf{x}_{\ell,h}$ before $W_O$, while the neuron probe reads scalar MLP activations $n_{\ell,j}$ before $W_{\rm down}$.
Both probes predict final-answer correctness from the reader's internal representations (\hyperref[sec:rq1]{RQ1} and \hyperref[sec:rq2]{RQ2}).}
\label{fig:glassbox-overview}
\end{figure}

\begin{tcolorbox}[width=\linewidth,colback=blue!3!white,colframe=black,boxrule=0.5pt,arc=3pt,boxsep=0pt,left=5pt,right=5pt,top=4pt,bottom=4pt,before skip=5pt,after skip=5pt,halign=center,fontupper=\itshape]
\textbf{Can an open-weight reader tell whether a closed model's final answer is correct?}
\end{tcolorbox}

Recent work has  explored how to detect errors in LLM-generated answers. These approaches include comparing sampled responses~\citep{manakul-etal-2023-selfcheckgpt}, tracing a generator's computations~\citep{zhao2026verifying}, or examining attention patterns~\citep{chuang-etal-2024-lookback,pmlr-v306-vazhentsev26a}.
In a setting closer to ours, \citet{sriramanan2024llmcheck} use an auxiliary model's hidden states and attention maps to detect hallucinations in a single response.
We build on this idea with \textbf{\textsc{Glassbox}}, a verifier whose frozen open-weight reader processes both the problem and the closed model's written solution (\autoref{fig:glassbox-overview}).
Inspired by Inference-Time Intervention~\citep{li2023}, we train \textbf{\textit{separate linear probes}} to predict whether the final answer is correct, one using activations from selected attention heads and the other using activations from selected MLP neurons.

Glassbox uses activations from selected heads or neurons to score a closed model's solution.
\textbf{How much of this predictive signal can a single MLP neuron in the reader capture?}
Prior work reads interpretable information from internal activations: sparse probes identify small neuron sets associated with recognizable text properties~\citep{gurnee2023haystack}, while sparse autoencoders recover interpretable features from combinations of neuron activations~\citep{bricken2023monosemanticity}.
\citet{gao2025h} identify neurons associated with hallucinations in a model's own responses, and \citet{pmlr-v306-chen26eo} find that neuron activation patterns are more similar across correct responses than across incorrect ones.
We now look for an error signal in the activation of a single reader neuron. In Qwen3.5-9B, one neuron selected on AIME predicts incorrect final answers on Omni-MATH with an AUROC of 0.829. We call this predictive unit a \textbf{\textit{strong neuron}}. We also observe cross-benchmark transfer with a small subset of neurons: a probe using just five Llama-3.1-8B neurons selected on AIME achieves an AUROC of 0.765 on Omni-MATH without retraining.

Building on these findings, we turn internal correctness signals into a practical mechanism for improving LLM reasoning.
Conventional majority voting~\citep{wang2023selfconsistency,aggarwal2023let} selects answers based on their frequency rather than the estimated correctness of individual solutions.
We instead use a logistic regression probe on selected heads or MLP neurons to \textbf{\textit{weight each solution by its estimated probability of correctness}}, selecting the answer with the highest cumulative weight. 
This formulation further enables \textbf{\textit{adaptive sampling}}: we stop once the leading answer's cumulative weight exceeds that of the runner-up by a predefined margin.
On AIME, the Qwen3.5-9B head probe improves accuracy from 69.5\% to 73.7\%, and matches five-solution majority voting with only two solutions per problem on average.

\par\smallskip
\noindent\begin{minipage}{\linewidth}
\raggedright
Our study centers on three research questions:
\begin{description}[leftmargin=3.3em,labelwidth=2.75em,labelsep=.55em,
                    align=left,font=\normalfont\bfseries,topsep=3pt,
                    itemsep=2pt,parsep=0pt,partopsep=0pt]
\item[{\hyperref[sec:rq1]{RQ1.}}] Can a frozen open-weight reader detect incorrect answers in a closed model's outputs?
\item[{\hyperref[sec:rq2]{RQ2.}}] How well can a single neuron or head predict errors, and can a probe on just a few neurons transfer across benchmarks?
\item[{\hyperref[sec:rq3]{RQ3.}}] Can probing the reader's internal states improve LLMs' reasoning?
\end{description}
\end{minipage}\par

\vspace{5pt}
\noindent\textbf{Our contributions are summarized as follows:}\par\nopagebreak
\begin{enumerate}[label=\textbf{\arabic*.},leftmargin=1.75em,labelsep=.5em,
                  align=left,topsep=3pt,itemsep=3pt,parsep=0pt,partopsep=0pt]

\item \textbf{We introduce \textsc{Glassbox}, a representation-based verifier for black-box LLM reasoning.}
By probing the internal activations of a frozen open-weight reader, \textsc{Glassbox} enables better verification without access to the generator's internal states or fine-tuning of either model.

\item \textbf{We uncover transferable correctness signals at the single-neuron level across datasets.}
A single neuron can predict another LLM's errors, with predictive signals that generalize across reasoning benchmarks without further adaptation.

\item \textbf{We demonstrate the value of internal correctness signals for accurate and sample-efficient reasoning.}
\textsc{On-Demand Weighted Voting} leverages these signals for answer selection and adaptive sampling, improving the trade-off between accuracy and sampling cost.
\end{enumerate}

\section{Preliminaries}
\label{sec:prelim}
\paragraph{Problem setup.}
For each problem $x$, a closed-source LLM called \textbf{generator} writes a solution $S=\{s_1,\ldots,s_m, s_a\}$ with $m$ steps and final answer $s_a$. Our goal is to adapt a smaller open-weight LLM as the \textbf{reader} to verify $s_a$ given $x$ and $S$. 
The reader's task is to predict a label $y$ for each solution, where \(y=1\) if the generator's final answer is actually incorrect and \(y=0\) otherwise.
We consider two reader inputs: $u_{\rm pre}=(x,s_1,\ldots,s_m)$ in the \emph{pre-answer} setting 
and $u_{\rm with}=(x,s_1,\ldots,s_m,s_a)$ in the \emph{with-answer} setting.
For probing, we extract residual-stream vectors, attention-head outputs,
and MLP-neuron activations at the final  position of the reader input: 
the last token of $s_m$ for pre-answer and of $s_a$ for
with-answer (\autoref{fig:glassbox-overview}).

\paragraph{Transformer.}
We consider a transformer-based LM reader $f_\theta(\cdot)$
with $L$ stacked decoder layers, where each layer
$\ell\in\{1,\ldots,L\}$ consists of a multi-head self-attention
block $\operatorname{Attn}^{(\ell)}(\cdot)$ and a feed-forward
network $\operatorname{MLP}^{(\ell)}(\cdot)$.
For an input token sequence $u=(u_1,\ldots,u_T)$,
we denote the hidden representation of token $u_t$
after layer $\ell$ as
$\mathbf h_t^{(\ell)}\in\mathbb R^d$,
where $d$ is the hidden dimension and
$\mathbf h_t^{(0)}$ is the input embedding.
Let
$\mathbf H^{(\ell)}
=(\mathbf h_1^{(\ell)},\ldots,\mathbf h_T^{(\ell)})$
denote the sequence of hidden representations.
Each layer updates the hidden state by adding the attention output and the MLP output:
\begin{equation}
\begin{aligned}
\mathbf h_{\mathrm{mid},t}^{(\ell)}
&= \mathbf h_t^{(\ell-1)}
 + \operatorname{Attn}^{(\ell)}
   \!\left(\mathbf H^{(\ell-1)}\right)_t,
\\
\mathbf h_t^{(\ell)}
&= \mathbf h_{\mathrm{mid},t}^{(\ell)}
 + \operatorname{MLP}^{(\ell)}
   \!\left(\mathbf h_{\mathrm{mid},t}^{(\ell)}\right).
\end{aligned}
\label{eq:reader_block}
\end{equation}
Here $\mathbf h_{\mathrm{mid},t}^{(\ell)}$
is the state after the attention update;
normalization is implicit in the two modules.

\paragraph{Residual stream.}
The residual probe reads the hidden state at the final position after layer $\ell$:
\begin{equation}
\mathbf h_T^{(\ell)}
= \mathbf H^{(\ell)}[-1] \in \mathbb R^d.
\label{eq:residual_readout}
\end{equation}
Here $[-1]$ selects the last hidden vector in
$\mathbf H^{(\ell)}$, corresponding to the final input token $u_T$.

\paragraph{Attention heads.}
Let $\mathbf q_T$ be the query vector at the final token, and let $\mathbf k_i\in\mathbb R^{d_k}$
and $\mathbf v_i$ be the key and value vectors
at token position $i$, for $i=1,\ldots,T$.
Causal attention at the final token
computes a weighted sum of the value vectors $\mathbf v_i$:
\begin{equation}
\begin{aligned}
\alpha_i
&= \frac{
    \exp(\mathbf q_T^\top\mathbf k_i/\sqrt{d_k})
   }{
    \sum_{j=1}^{T}
    \exp(\mathbf q_T^\top\mathbf k_j/\sqrt{d_k})
   },
\qquad
\mathbf x
&= \sum_{i=1}^{T}\alpha_i\mathbf v_i.
\end{aligned}
\label{eq:attention_head}
\end{equation}
We denote this output for head $h$ in layer $\ell$ by
$\mathbf x_{\ell,h}\in\mathbb R^{d_h}$.
The outputs of $H$ heads are concatenated and projected
by the output projection $W^{\mathrm O}_{\ell}$:
\begin{equation}
\mathbf a_{\ell}
= W^{\mathrm O}_{\ell}
  [\mathbf x_{\ell,1};\ldots;\mathbf x_{\ell,H}],
\label{eq:attention_write}
\end{equation}
$\mathbf a_\ell$ is the attention output
added to the residual stream at $t=T$.
We probe $\mathbf x_{\ell,h}$ before projection.

\paragraph{MLP neurons.}
An MLP contains $d_{\mathrm{MLP}}$ neurons,
each using its own learned weights to compute
a scalar value $n_j\in\mathbb R$
from the input $\mathbf z$.
These values, called neuron activations, form the vector
$\mathbf n=(n_1,\ldots,n_{d_{\mathrm{MLP}}})^\top
\in\mathbb R^{d_{\mathrm{MLP}}}$.
The down-projection matrix $W_{\mathrm{down}}$
then combines these activations to produce
the MLP output $\mathbf m$.
For the gated MLPs in Llama and Qwen3,
the normalized input $\mathbf z$ passes through
two learned linear transformations.
We apply the SiLU activation function to the first result,
then multiply the two results elementwise:
\begin{equation}
\begin{aligned}
\mathbf n
&= \operatorname{SiLU}(W_{\mathrm{gate}}\mathbf z)
   \odot (W_{\mathrm{up}}\mathbf z),
\qquad
\mathbf m
&= W_{\mathrm{down}}\mathbf n.
\end{aligned}
\label{eq:mlp_neurons}
\end{equation}
Here $\odot$ multiplies corresponding elements
of the two vectors.
At layer $\ell$, $\mathbf z$ is the normalized
intermediate state $\mathbf h_{\mathrm{mid},T}^{(\ell)}$.
The down projection $W_{\mathrm{down}}$
converts $\mathbf n$ into the MLP output $\mathbf m$,
which is added to the residual stream.
We probe individual MLP neurons by reading
their activations before the down projection.
Specifically, $n_{\ell,j}$ denotes the activation
of neuron $j$ in layer $\ell$, and serves as
the input to its single-neuron probe
(\autoref{fig:mlp-neuron-readout}).

\paragraph{Probes.}
Each probe is an $\ell_2$-regularized logistic regression on standardized features $\tilde{\mathbf z}(u)$,
\begin{equation}
p(y=1\mid u)
= \sigma\!\left(
  \mathbf w^\top\tilde{\mathbf z}(u)+b
  \right),
\label{eq:probe}
\end{equation}
where $\mathbf z(u)$ is one of three readouts.
The \emph{residual probe} reads the residual stream
$\mathbf h_T^{(\ell)}$ of one layer;
its layer is fixed per dataset.
The \emph{head probe} concatenates the $K$ head outputs
with the highest validation AUROC when probed individually.
The \emph{neuron probe} concatenates the $N$ neurons
$n_{\ell,j}$ ranked highest by how far the AUROC of their activation lies from $0.5$.

\begin{table}[htbp]
\centering
\caption{Evaluation datasets. GPT-5.1 writes one solution per example.
LEXam contains 1,847 English or German questions, whose variants
with 4, 8, 16, or 32 answer options yield 4,696 examples.}
\label{tab:datasets}
\tablefont
\definecolor{gbHair}{HTML}{B9C0C6}
\newcommand{\gbHair}{\arrayrulecolor{gbHair}\cmidrule[.3pt]{1-4}\arrayrulecolor{black}}
\setlength{\aboverulesep}{0pt}
\setlength{\belowrulesep}{0pt}
\setlength{\tabcolsep}{7pt}
\renewcommand{\arraystretch}{1.05}
\begin{tabular}{@{}llrl@{}}
\toprule[.8pt]
\rule{0pt}{10.5pt}\textbf{Domain} & \textbf{Dataset} & \textbf{Examples} & \textbf{Answer} \\[1pt]
\midrule[.5pt]
\multirow{3}{*}{\textbf{Math}}
 & AIME, 1983--2024~\citep{zhang2025aime} & 933   & integer \\
 & Fresh-2025                              & 271   & integer \\
 & Omni-MATH~\citep{gao2024}               & 1,000 & free-form \\
\gbHair
\textbf{Law}
 & LEXam~\citep{fan2026lexam}              & 4,696 & 4--32 options \\
\gbHair
\textbf{Medicine}
 & MedXpertQA~\citep{zuo2025medxpertqa}    & 2,450 & 10 options \\
\bottomrule[.8pt]
\end{tabular}
\end{table}

\begin{table}[H]
\centering
\caption{Predicting GPT-5.1 answer correctness across five datasets
(AUROC~$\uparrow$).
Average is the unweighted mean across datasets.
Bold and underline mark the best and second-best AUROCs per column.
The shaded top row$^{*}$ reports GPT-5.1's own answer accuracy (not AUROC) and is shown for reference only; it is excluded from ranking.}
\label{tab:indomain}
\fontsize{7.3pt}{9.2pt}\selectfont
\definecolor{gbAvg}{HTML}{E3EDF7}
\definecolor{gbHair}{HTML}{B9C0C6}
\definecolor{gbRef}{HTML}{EEEEEE}
\setlength{\aboverulesep}{0pt}
\setlength{\belowrulesep}{0pt}
\newcommand{\gbSub}[1]{{\fontsize{6.6pt}{7.5pt}\selectfont #1}}
\newcommand{\gbSide}[3]{\multirow{#1}{*}[#2]{\textbf{#3}}}
\newcommand{\gbHair}{\arrayrulecolor{gbHair}\cmidrule[.3pt](l{2pt}){2-9}\arrayrulecolor{black}}
\setlength{\tabcolsep}{2.8pt}
\renewcommand{\arraystretch}{1.00}
\begin{threeparttable}
\begin{tabularx}{\textwidth}{l<{\hspace{2.4pt}}l>{\raggedright\arraybackslash}Xccccc>{\columncolor{gbAvg}}c}
\toprule[.8pt]
 & \multirow{2}{*}{\textbf{Type}} & \multirow{2}{*}{\textbf{Method}}
 & \multicolumn{3}{c}{\rule{0pt}{10.5pt}\textbf{Math}} & \textbf{Law} & \textbf{Medicine} & \\[-1pt]
\cmidrule(lr){4-6}\cmidrule(lr){7-7}\cmidrule(lr){8-8}
 &  &  & \gbSub{AIME} & \gbSub{Fresh-2025} & \gbSub{Omni-MATH} & \gbSub{LEXam} & \gbSub{MedXpertQA} & \multirow{-2}{*}{\textbf{Average}} \\[1pt]
\midrule[.5pt]
\rowcolor{gbRef}
 & \textbf{GPT-5.1} & \textit{Answer accuracy}$^{*}$ & \textit{0.548} & \textit{0.320} & \textit{0.547} & \textit{0.550} & \textit{0.433} & \cellcolor{gbRef}\textit{0.479} \\
\midrule[.5pt]
\gbSide{9}{-4.6pt}{Baselines} & \textbf{Likelihood} & Llama NLL$^{\dagger}$ & 0.770 & 0.751 & 0.801 & 0.538 & 0.551 & 0.682 \\
\gbHair
 & \multirow{5}{*}{\textbf{LLM-as-Judge}} & Llama-3.1-8B-Instruct & 0.687 & 0.545 & 0.618 & 0.542 & 0.489 & 0.576 \\
 &  & Qwen3-8B & 0.829 & 0.731 & 0.789 & 0.570 & 0.461 & 0.676 \\
 &  & Qwen3.5-9B & 0.897 & \textbf{0.881} & 0.886 & 0.702 & 0.578 & 0.789 \\
 &  & DeepSeek-R1-Distill-Qwen-7B$^{\dagger}$ & 0.728 & 0.651 & 0.695 & 0.553 & 0.462 & 0.618 \\
 &  & Gemma 4 E4B (reasoning) & 0.864 & 0.795 & 0.806 & 0.630 & 0.505 & 0.720 \\
\gbHair
 & \textbf{\makecell[l]{Multi-agent\\Debate}} & \makecell[l]{Gemma 4 E4B\\(3 agents, 2 rounds)} & 0.872 & 0.804 & 0.831 & 0.551 & 0.540 & 0.720 \\
\gbHair
 & \multirow{2}{*}{\textbf{Trained PRM$^{\dagger}$}} & Qwen2.5-Math-PRM-7B (min) & 0.813 & 0.779 & 0.779 & 0.581 & 0.490 & 0.688 \\
 &  & Qwen2.5-Math-PRM-7B (last) & 0.823 & 0.718 & 0.819 & 0.566 & 0.497 & 0.685 \\
\midrule[.5pt]
\gbSide{12}{0pt}{\makecell[l]{Glassbox\\(ours)}} & \multirow{4}{*}{\textbf{\makecell[l]{Best\\Residual Probe}}} & Llama-3.1-8B-Instruct & 0.866 & 0.748 & 0.821 & 0.741 & 0.643 & 0.764 \\
 &  & Qwen3-8B & 0.871 & 0.795 & 0.882 & 0.745 & 0.658 & 0.790 \\
 &  & Qwen3.5-9B & 0.897 & 0.761 & 0.889 & 0.757 & \underline{0.685} & 0.798 \\
 &  & Gemma 4 E4B & 0.879 & 0.794 & 0.880 & 0.753 & 0.672 & 0.796 \\
\gbHair
 & \multirow{4}{*}{\textbf{\makecell[l]{Top-\textit{K}\\Head Probe}}} & Llama-3.1-8B-Instruct & 0.853 & 0.728 & 0.847 & 0.740 & 0.673 & 0.768 \\
 &  & Qwen3-8B & 0.892 & 0.797 & 0.874 & 0.758 & 0.635 & 0.791 \\
 &  & Qwen3.5-9B & \underline{0.908} & 0.817 & \underline{0.899} & \textbf{0.793} & \textbf{0.703} & \textbf{0.824} \\
 &  & Gemma 4 E4B & 0.871 & 0.806 & 0.870 & \underline{0.784} & 0.682 & 0.803 \\
\gbHair
 & \multirow{4}{*}{\textbf{\makecell[l]{Top-\textit{N}\\Neuron Probe}}} & Llama-3.1-8B-Instruct & 0.855 & 0.744 & 0.844 & 0.739 & 0.643 & 0.765 \\
 &  & Qwen3-8B & 0.894 & 0.803 & 0.885 & 0.741 & 0.634 & 0.791 \\
 &  & Qwen3.5-9B & \textbf{0.910} & \underline{0.818} & \textbf{0.901} & 0.770 & 0.680 & \underline{0.816} \\
 &  & Gemma 4 E4B & 0.886 & 0.801 & 0.892 & 0.750 & 0.656 & 0.797 \\
\bottomrule[.8pt]
\end{tabularx}%
\begin{tablenotes}[flushleft]
\tablenotefont
\item[] $^{*}$ Reference row: the fraction of questions GPT-5.1 answers correctly (ground-truth accuracy), not a verifier's AUROC; excluded from ranking.
$\dagger$ Evaluated on solutions within the PRM token limit.
Debate follows \citet{du2024improving}.
\end{tablenotes}
\end{threeparttable}
\end{table}

\section{RQ1: Can an Open Reader Detect a Closed Model's Errors?}\label{sec:rq1}

\paragraph{Glassbox.}
Glassbox predicts final-answer errors from selected
internal activations of the reader (Figure~\ref{fig:glassbox-overview}).
We fit one logistic probe per head on a subset of the training problems and rank heads by AUROC on a disjoint subset.
Neurons are ranked by $\lvert\operatorname{AUROC}(n_{\ell,j})-0.5\rvert$, since AUROC values near either 0 or 1 indicate strong discrimination between correct and incorrect answers.
We concatenate the top-$K$ head outputs or top-$N$ neuron activations at the final input token:
\begin{equation}
\label{eq:glassbox-topk}
\begin{aligned}
\mathbf{z}_{K}^{\mathrm{head}}(u)
  &= [\mathbf{x}_{\ell_1,h_1}(u);
      \ldots;
      \mathbf{x}_{\ell_K,h_K}(u)],\\[2pt]
\mathbf{z}_{N}^{\mathrm{neuron}}(u)
  &= [n_{\ell_1,j_1}(u),\ldots,
      n_{\ell_N,j_N}(u)]^\top.
\end{aligned}
\end{equation}
We standardize these features and train a joint logistic probe to predict final-answer errors.

\paragraph{Experimental Setup.} We prompt GPT-5.1 to generate solutions in numbered steps with reasoning mode disabled. 
We apply Glassbox to four frozen open-weight LLMs as readers: Llama-3.1-8B-Instruct, 
Qwen3-8B, Qwen3.5-9B, and Gemma 4 E4B. 
We evaluate on five datasets covering mathematics, law, and medicine (\autoref{tab:datasets}).
For each dataset, we use five outer folds for evaluation and five inner folds to select the best $K$ or $N$ by mean validation AUROC, grouping examples by problem in all splits.
After selection, we repeat unit ranking and refit the joint probe on the complete outer training split. We search $K\in\{5,10,20,50,100,\mathrm{Full}\}$ and
$N\in\{20,128,512,2560,5120,10240,20480,\mathrm{Full}\}$.
We report AUROC from pooled predictions across the five outer test folds.

\paragraph{Small open readers detect closed-model errors from their own representations.}
Across the readers, residual, head, and neuron probes achieve five-dataset mean AUROCs of 0.764--0.798, 0.768--0.824, and 0.765--0.816, respectively (\autoref{tab:indomain}). All three probe types outperform their corresponding LLM-as-Judge baselines on average.
The Qwen3.5-9B head probe is highest at 0.824, compared with 0.789 for the same model as a judge.
Head and neuron probes are close on mathematics, with a maximum gap of 0.022 AUROC across the twelve reader--dataset pairs.
On LEXam and MedXpertQA, head probes score higher than neuron probes for every reader.

\begin{table}[!t]
\centering
\caption{Cross-dataset generalization of Glassbox correctness predictors
(AUROC~$\uparrow$). All probes are trained  on AIME and evaluated
on target datasets without retraining. Bold marks the highest AUROC per dataset.}
\label{tab:ood}
\tablefont
\definecolor{gbHair}{HTML}{B9C0C6}
\setlength{\aboverulesep}{0pt}
\setlength{\belowrulesep}{0pt}
\newcommand{\gbSub}[1]{{\scriptsize #1}}
\newcommand{\gbHair}{\arrayrulecolor{gbHair}\cmidrule[.3pt]{1-6}\arrayrulecolor{black}}
\setlength{\tabcolsep}{2.8pt}
\renewcommand{\arraystretch}{1.00} %
\begin{threeparttable}
\begin{tabularx}{\textwidth}{@{}l@{\hspace{10pt}}l*{4}{>{\centering\arraybackslash}X}@{}}
\toprule[.8pt]
\multirow{2}{*}{\textbf{Type}} & \multirow{2}{*}{\textbf{Reader}}
 & \multicolumn{2}{c}{\rule{0pt}{10.5pt}\textbf{Math}} & \textbf{Law} & \textbf{Medicine} \\[-1pt]
\cmidrule(lr){3-4}\cmidrule(lr){5-5}\cmidrule(lr){6-6}
 & & \gbSub{Fresh-2025} & \gbSub{Omni-MATH} & \gbSub{LEXam} & \gbSub{MedXpertQA} \\[1pt]
\midrule[.5pt]
\multirow{3}{*}{\textbf{Residual Probe}}
 & Llama-3.1-8B-Instruct & 0.794 & 0.796 & 0.522 & 0.527 \\
 & Qwen3-8B              & 0.847 & 0.820 & 0.564 & 0.515 \\
 & Gemma 4 E4B           & \textbf{0.874} & 0.821 & 0.613 & \textbf{0.568} \\
\gbHair
\multirow{3}{*}{\textbf{Head Probe}}
 & Llama-3.1-8B-Instruct & 0.793 & 0.817 & 0.512 & 0.537 \\
 & Qwen3-8B              & 0.861 & \textbf{0.869} & 0.609 & 0.516 \\
 & Gemma 4 E4B           & 0.865 & 0.851 & \textbf{0.659} & 0.541 \\
\bottomrule[.8pt]
\end{tabularx}%
\end{threeparttable}
\end{table}

\begin{figure}[t]
\centering
\begin{minipage}[c]{.655\textwidth}
  \centering
  \includegraphics[width=\linewidth]{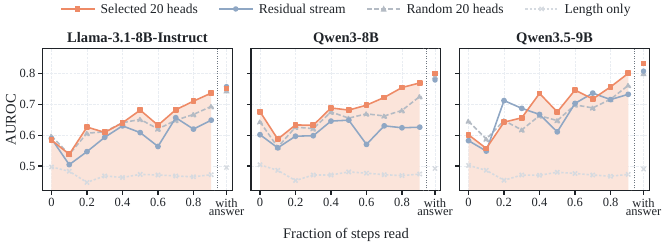}
\end{minipage}\hfill
\begin{minipage}[c]{.315\textwidth}
  \centering
  \fontsize{7pt}{9pt}\selectfont %
  \definecolor{gbAvg}{HTML}{E3EDF7}
  \definecolor{gbHair}{HTML}{B9C0C6}
  \setlength{\aboverulesep}{0pt}
  \setlength{\belowrulesep}{0pt}
  \newcommand{\gbSub}[1]{{\scriptsize #1}}
  \newcommand{\gbP}[1]{\cellcolor{gbAvg}#1}
  \newcommand{\gbSec}[1]{\multicolumn{3}{@{}l}{\rule{0pt}{10pt}\textbf{#1}} & \gbP{}}
  \setlength{\tabcolsep}{3.5pt}
  \begin{tabular}{@{}lccc}
  \toprule[.8pt]
  \rule{0pt}{10pt}\gbSub{Stratum} & \gbSub{\textit{N}} & \gbSub{Entropy} & \gbP{\gbSub{Probe}} \\[1pt]
  \midrule[.5pt]
  \gbSec{By year} \\
  1983\textendash1999 & 224 & 0.775 & \gbP{\textbf{0.817}} \\
  2000\textendash2009 & 284 & 0.741 & \gbP{\textbf{0.801}} \\
  2010\textendash2019 & 292 & 0.760 & \gbP{\textbf{0.841}} \\
  2020\textendash2024 & 133 & 0.781 & \gbP{\textbf{0.804}} \\
  \arrayrulecolor{gbHair}\specialrule{.3pt}{0pt}{0pt}\arrayrulecolor{black}
  \gbSec{By problem number} \\
  1\textendash5   & 313 & 0.785 & \gbP{\textbf{0.801}} \\
  6\textendash10  & 310 & 0.708 & \gbP{\textbf{0.784}} \\
  11\textendash15 & 310 & 0.759 & \gbP{\textbf{0.819}} \\[1pt]
  \bottomrule[.8pt]
  \end{tabular}
\end{minipage}\par\medskip
\begin{minipage}[t]{.65\textwidth}
  \caption{\textbf{Errors are detectable before the answer is written.} AUROC for predicting a wrong final answer on Fresh-2025 as each reader sees more of GPT-5.1's steps; \emph{with answer} adds the final-answer step. Selected heads are the top 20 by training-fold AUROC; random heads average 10 draws of 20.}
  \label{fig:early-warning}
\end{minipage}\hfill
\begin{minipage}[t]{.33\textwidth}
  \captionsetup{type=table,position=bottom}%
  \captionof{table}{AIME AUROC within strata. Year and problem-number groups partition the same data in different ways. Bold marks the higher AUROC in each row.}
  \label{tab:strata}
\end{minipage}
\end{figure}

\paragraph{Probes transfer within mathematics and predict errors from partial solutions.}
Residual and head probes trained on AIME achieve AUROCs of 0.793--0.874 on Fresh-2025 and 0.796--0.869 on Omni-MATH without retraining (\autoref{tab:ood}).
However, these probes generalize less well to law and medicine, reaching at most 0.659 AUROC on LEXam and 0.568 on MedXpertQA.
Within AIME, the probe exceeds reader entropy in every year and problem-number stratum examined (\autoref{tab:strata}).
We also use 20 selected heads to predict final-answer errors on Fresh-2025 when the reader has seen only an initial fraction of the solution steps (\autoref{fig:early-warning}).
AUROC generally increases as more steps are read and improves further when the final-answer step is added.
At the last pre-answer prefix, selected-head probes outperform residual probes while the length-only baseline remains near chance.

\begin{tkbox}
\tkhead{1}{Detecting errors}\textbf{Probes on a frozen reader's internal activations can detect another model's errors more accurately than the same reader acting as a judge.} These signals can predict errors before the final-answer step and transfer across math benchmarks.
\end{tkbox}

\begin{figure}[!htb]
\centering
\includegraphics[width=\linewidth]{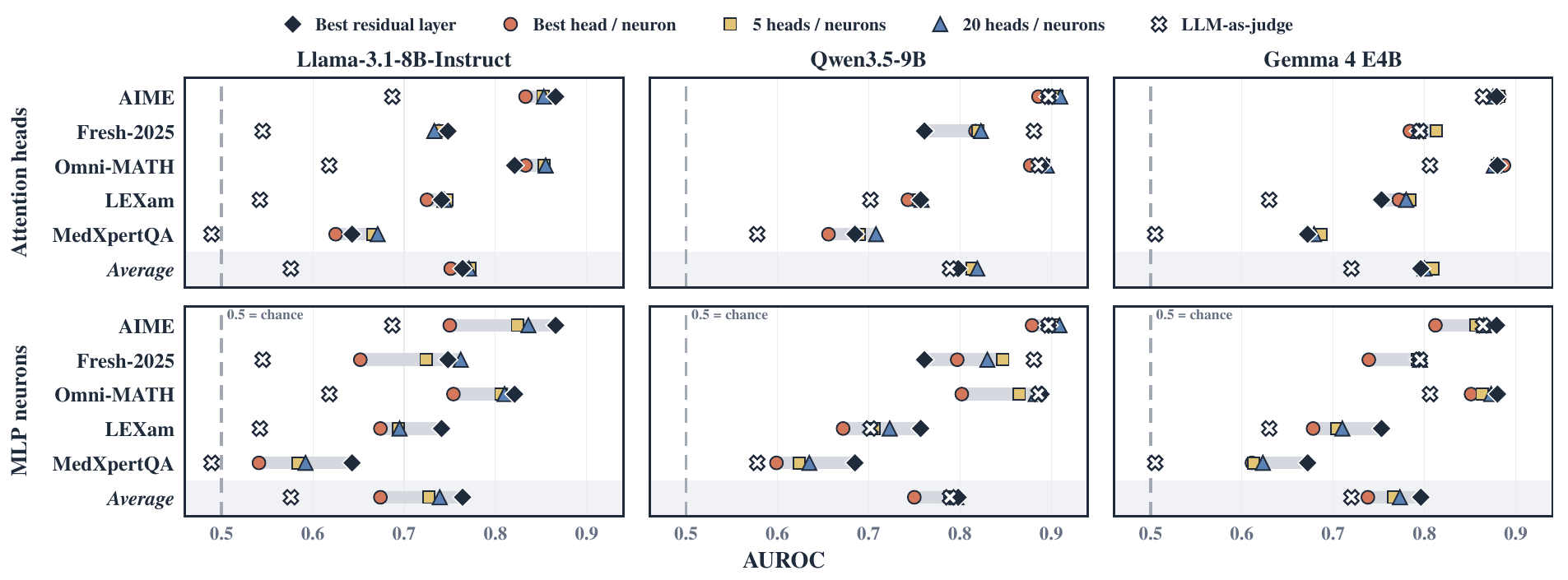}
\caption{\textbf{Within-dataset error detection across reader representations.}
Three frozen readers evaluate GPT-5.1 solutions, with probes trained and tested separately on five datasets. Rows compare head and neuron probes; markers show the best single unit, top-5 and top-20 probes, the best residual layer, and LLM-as-judge. Shaded rows show dataset averages; dashed lines mark chance AUROC (0.5).}
\label{fig:rq2-llama}
\end{figure}

\begin{figure}[htbp]
\centering
\includegraphics[width=0.95\textwidth]{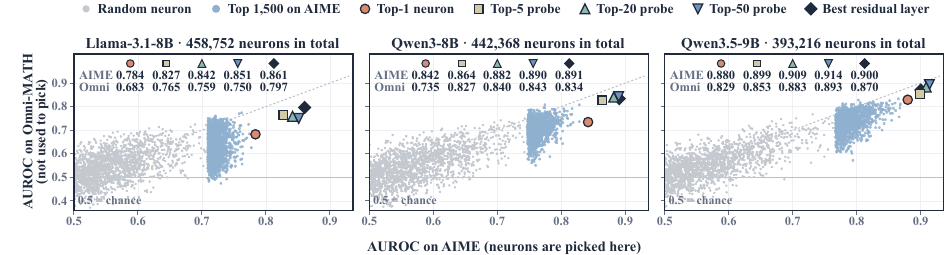}
\caption{\textbf{Neuron probes transfer from AIME to Omni-MATH.}
Each dot represents an MLP neuron, with its error-prediction direction determined on AIME and fixed on Omni-MATH. Large markers show the top-1 AIME neuron, top-5/20/50 neuron probes, and a residual probe, all selected or trained on AIME.}
\label{fig:rq2-neuron-map}
\end{figure}

\section{RQ2: How Predictive Are Individual Heads and Neurons?}\label{sec:rq2}

We now examine how well individual heads and neurons predict final-answer errors.
We first evaluate how well individual neurons predict answer correctness and test whether a five-neuron probe transfers across datasets.
We then compare probes based on selected heads or neurons with those using randomly selected units or full residual vectors.
Finally, we examine how specific the predictive signal is using textual controls and activation interventions.

\paragraph{One for error prediction, five for cross-dataset transfer.}
Single-neuron probes achieve mean AUROCs of 0.674, 0.750, and 0.738 across Llama, Qwen3.5, and Gemma, respectively (\autoref{fig:rq2-llama}). 
On AIME, a single Qwen3.5 neuron reaches 0.879 AUROC, compared with 0.897 for the best residual layer.
\autoref{fig:rq2-neuron-map} compares neuron-level AUROCs on AIME and Omni-MATH across three readers.
In a separate transfer test, five Llama neurons selected on AIME achieve 0.765 AUROC on Omni-MATH without retraining, compared with 0.797 for the full residual. 
On Omni-MATH, a single AIME-selected Qwen3.5 neuron achieves 0.829 AUROC, while a 50-neuron probe reaches 0.893, surpassing the AIME-trained residual probe.

\paragraph{How specific is the signal?}
We compare probes using 20 Llama heads or 2,560 neurons, both with 2,560 input dimensions.
20 Llama heads exceed 2,560 neurons by 0.022 AUROC on LEXam (95\% interval $[0.011,0.032]$), the only dataset whose interval excludes zero. 
Probes using randomly selected heads or neurons often perform nearly as well as those using selected units, suggesting that predictive information is spread across multiple units.
Head probes also outperform lexical controls on four datasets, although question text alone matches them on LEXam. 
Finally, replacing the reader's internal activations can change its judgment of whether a solution is correct.
The effect varies across readers and the token positions where activations are replaced (Appendix~\ref{app:gb-extra-controls}).

\begin{tkbox}
\tkhead{2}{Heads and neurons}\textbf{Individual neurons can carry a strong predictive signal.} Transfer to a second benchmark supports the informativeness of a five-neuron readout. Which units the reader needs for verification remains open.
\end{tkbox}

\section{RQ3: Can Internal Correctness Signals from the Reader Improve Test-Time Reasoning?}\label{sec:rq3}
Repeated sampling can improve LLM reasoning by generating multiple candidate solutions, but it requires two decisions: which answer to select and when to stop sampling. Majority voting selects the answer that appears most often~\citep{wang2023selfconsistency, aggarwal2023let}.
However, majority voting gives every solution an equal vote. Building on RQ1 and RQ2, we investigate \textbf{\textit{whether reweighting votes by a head or neuron probe's estimate of answer correctness improves accuracy on the same set of solutions.}} We then ask whether early stopping by our probe can match the accuracy of a five-solution majority vote with fewer generated solutions.

\subsection{Method: On-Demand Weighted Voting}

\begin{figure}[!t]
\centering
\begingroup
\definecolor{zInk}{HTML}{242428}%
\definecolor{zBlue}{HTML}{C5D5F0}%
\definecolor{zBlueD}{HTML}{5B82C8}%
\definecolor{zOr}{HTML}{F8D9BA}%
\definecolor{zOrD}{HTML}{E59A5F}%
\definecolor{zZoom}{HTML}{D5E1F5}%
\definecolor{zLine}{HTML}{B9BEC8}%
\definecolor{zIce}{HTML}{3F7FD0}%
\definecolor{zFlame}{HTML}{E4572E}%
\definecolor{zFlameIn}{HTML}{F8B63A}%
\definecolor{zBg}{HTML}{F1F4FA}%
\resizebox{\linewidth}{!}{%
\begin{tikzpicture}[x=1cm,y=1cm,draw=zInk,text=zInk,line cap=round,line join=round,
 font=\rmfamily\fontsize{7}{8}\selectfont,
 flow/.style={-{Stealth[length=1.35mm,width=.95mm]},line width=.55pt},
 wire/.style={line width=.48pt},
 box/.style={draw=zInk,fill=zBg,rounded corners=4pt,line width=.6pt},
 card/.style={draw=zInk,fill=white,rounded corners=1.6pt,inner xsep=3pt,inner ysep=2.5pt,line width=.5pt},
 head/.style={font=\rmfamily\bfseries\fontsize{8}{8.9}\selectfont,inner sep=0pt},
 smalltext/.style={font=\rmfamily\fontsize{7}{8}\selectfont,inner sep=1pt},
 comp/.style={font=\rmfamily\bfseries\fontsize{7}{8}\selectfont,inner sep=0pt},
 mono/.style={font=\rmfamily\fontsize{7}{8}\selectfont,inner sep=0pt,anchor=west},
 plus/.style={draw,circle,fill=white,inner sep=0pt,minimum size=.26cm,line width=.48pt}]
\useasboundingbox (0,.10) rectangle (16,-4.335);
\newcommand{\zstrip}[4]{%
 \foreach \c in {1,...,#3} \draw[fill=zBlue,line width=.4pt] ({#1+(\c-1)*.2},{#2-.1}) rectangle ++(.2,.2);
 \foreach \c in {#4} \draw[fill=zOr,line width=.4pt] ({#1+(\c-1)*.2},{#2-.1}) rectangle ++(.2,.2);}
\newcommand{\zpage}[2]{%
 \draw[fill=white,line width=.45pt,rounded corners=.8pt] (#1,#2-.2) rectangle ++(.46,.4);
 \foreach \dy/\len in {.1/.3,.0/.3,-.1/.19} \draw[zLine,line width=.7pt] (#1+.08,#2+\dy)--++(\len,0);}
\newcommand{\zsnow}[2]{%
 \foreach \a in {0,60,120} \draw[zIce,line width=.6pt] ($(#1,#2)+(\a:.115)$)--($(#1,#2)+(\a+180:.115)$);
 \foreach \a in {0,60,...,300} \draw[zIce,line width=.45pt] ($(#1,#2)+(\a:.07)$)--++(\a+55:.045) ($(#1,#2)+(\a:.07)$)--++(\a-55:.045);}
\newcommand{\zfire}[2]{%
 \fill[zFlame] (#1,#2-.125) .. controls +(-.15,0) and +(-.07,-.07) .. (#1-.065,#2+.045) .. controls +(.03,-.03) and +(-.02,-.05) .. (#1-.005,#2+.15) .. controls +(.06,-.05) and +(.15,0) .. (#1,#2-.125)--cycle;
 \fill[zFlameIn] (#1,#2-.105) .. controls +(-.075,0) and +(-.03,-.05) .. (#1-.005,#2+.035) .. controls +(.04,-.04) and +(.075,0) .. (#1,#2-.105)--cycle;}
\draw[box] (.05,.05) rectangle (5.25,-1.28);
\node[head] at (2.65,-.22) {Closed-source model writes $S_i$};
\node[smalltext] (q0) at (1.22,-.78) {Question $x$};
\draw[fill=white,line width=.45pt,rounded corners=1.2pt] (2.38,-.40) rectangle (4.72,-1.17);
\draw[flow] (q0.east)--(2.36,-.78);
\node[mono] at (2.52,-.55) {Step 1.\ \ ...};
\node[mono] at (2.52,-.78) {Step 2.\ \ ...};
\node[mono] at (2.52,-1.01) {Final answer: $a_i$};
\draw[box] (5.65,.05) rectangle (15.95,-1.28);
\node[head] at (10.8,-.22) {Glassbox: frozen open-weight reader + head/neuron probe};
\draw[flow] (4.72,-.78)--(5.63,-.78);
\zstrip{6.26}{-.74}{6}{}
\node[smalltext] at (6.86,-1.13) {tokens of $(x,S_i)$};
\draw[flow] (7.54,-.74)--(8.935,-.74);
\foreach \r in {0,1,2} \foreach \c in {0,...,7}
 \draw[fill=white,line width=.4pt] ({9.16+\c*.17},{-.585-\r*.155}) circle (.053);
\foreach \r/\c in {0/2,1/5,2/3}
 \draw[fill=zOrD,line width=.4pt] ({9.16+\c*.17},{-.585-\r*.155}) circle (.053);
\node[smalltext] at (9.755,-1.13) {top heads or neurons read};
\draw[flow] (10.575,-.74)--(11.84,-.74);
\node[card,fill=zOr!75] (pr) at (12.45,-.74) {\hspace{.25cm}probe};
\zfire{12.105}{-.745}
\zsnow{8.915}{-.53}
\draw[flow] (pr.east)--(13.42,-.74);
\node[smalltext,anchor=west,align=left] at (13.44,-.74) {$p_i$: probability\\that $a_i$ is wrong};
\draw[box] (.05,-1.76) rectangle (15.95,-4.30);
\node[head] at (8.0,-1.51) {On-demand weighted voting};
\def\ya{-2.38}\def\yb{-3.00}\def\yc{-3.62}\def\yt{-3.31}
\node[card] (g) at (1.63,\yb) {Closed-source model};
\foreach \i/\y/\a/\col/\m in {1/\ya/A/zBlue/\ding{55},2/\yb/B/zOr/\ding{51},3/\yc/B/zOr/\ding{51}} {
 \draw[flow] (g.east)--(3.45,\y);
 \node[smalltext] at (3.65,\y) {$r_\i$};
 \zpage{3.85}{\y}
 \draw[flow] (4.37,\y)--(4.67,\y);
 \node[draw,fill=\col,rounded corners=1pt,line width=.4pt,minimum size=.3cm,inner sep=0pt] (a\i) at (4.86,\y) {\a};
 \node[smalltext,anchor=west] at (5.04,\y) {\m};
 \draw[flow] (5.38,\y)--(5.68,\y);
}
\fill[white,rounded corners=3pt] (5.57,\ya+.30) rectangle (8.43,\yc-.27);
\draw[rounded corners=3pt,line width=.6pt] (7.71,\ya+.30)--(8.43,\ya+.30)--(8.43,\yc-.27)--(5.57,\yc-.27)--(5.57,\ya+.30)--(6.29,\ya+.30);
\node[comp] at (7.0,\ya+.30) {Glassbox};
\draw[fill=zBlue!45,rounded corners=2pt,line width=.5pt] (5.70,\ya+.13) rectangle (6.90,\yc-.15);
\draw[fill=zOr!75,rounded corners=2pt,line width=.5pt] (7.10,\ya+.13) rectangle (8.30,\yc-.15);
\zsnow{6.30}{\yb+.30}
\node[comp] at (6.30,\yb-.10) {Reader};
\zfire{7.70}{\yb+.48}
\node[comp,align=center] at (7.70,\yb-.14) {Head/\\neuron\\probe};
\foreach \y in {\ya,\yb,\yc} \draw[flow] (6.90,\y)--(7.08,\y);
\node[smalltext,anchor=west] at (8.5,-1.99) {vote weight $1-p_i$};
\draw[wire] (8.7,\ya+.24)--(8.7,\yc-.24);
\foreach \y/\len/\col in {\ya/.25/zBlueD,\yb/.9/zOrD,\yc/.81/zOrD} {
 \draw[flow] (8.30,\y)--(8.66,\y);
 \fill[\col] (8.7,\y-.11) rectangle ++(\len,.22);
}
\node[plus] (add) at (10.45,\yt) {$+$};
\draw[flow] (9.66,\yb)--(10.45,\yb)--(add.north);
\draw[flow] (9.57,\yc)--(10.45,\yc)--(add.south);
\node[smalltext,anchor=west] at (11.12,-1.99) {total $V_n(a)$};
\draw[wire] (11.2,\ya+.24)--(11.2,\yt-.24);
\draw[flow] (9.01,\ya)--(11.16,\ya);
\draw[flow] (add.east)--(11.16,\yt);
\node[smalltext,anchor=east] at (11.1,\ya+.19) {A};
\node[smalltext,anchor=east] at (11.1,\yt+.19) {B};
\fill[zBlueD] (11.2,\ya-.11) rectangle ++(.25,.22);
\fill[zOrD] (11.2,\yt-.11) rectangle ++(1.71,.22);
\draw[white,line width=.5pt] (12.1,\yt-.11)--(12.1,\yt+.11);
\draw[wire,densely dotted] (11.45,\ya-.11)--(11.45,-2.86);
\draw[wire,densely dotted] (12.91,\yt+.11)--(12.91,-2.86);
\draw[{Stealth[length=1.0mm,width=.8mm]}-{Stealth[length=1.0mm,width=.8mm]},line width=.48pt] (11.45,-2.86)--(12.91,-2.86);
\node[smalltext,fill=zBg,inner xsep=1.5pt] at (12.18,-2.86) {lead $\Delta_n$};
\draw[flow] (12.99,\yt)--(14.25,\yt);
\node[smalltext,anchor=south] at (13.62,\yt+.02) {$\Delta_n\ge\tau$};
\node[draw,fill=zOr,rounded corners=1.6pt,line width=.5pt,inner xsep=3.5pt,inner ysep=2.5pt,font=\rmfamily\bfseries\fontsize{7}{8}\selectfont] at (15.0,\yt) {return B};
\draw[flow] (13.5,\yt)--(13.5,-4.09)--(1.63,-4.09)--(g.south);
\fill (13.5,\yt) circle (.036);
\node[smalltext,fill=zBg,inner xsep=3pt] at (9.6,-4.09) {otherwise, while $n<k_{\max}$: sample $r_{n+1}$};
\end{tikzpicture}}%
\endgroup
\caption{\textbf{On-Demand Weighted Voting and adaptive stopping.} A probe on the frozen reader's attention heads or MLP neurons estimates the probability $p_i$ that solution $i$ is wrong (top). Each solution adds $1-p_i$ to its answer's total (bottom). In the example, sampling stops when B's lead over A reaches the threshold $\tau$.}
\label{fig:tts-flow}
\end{figure}
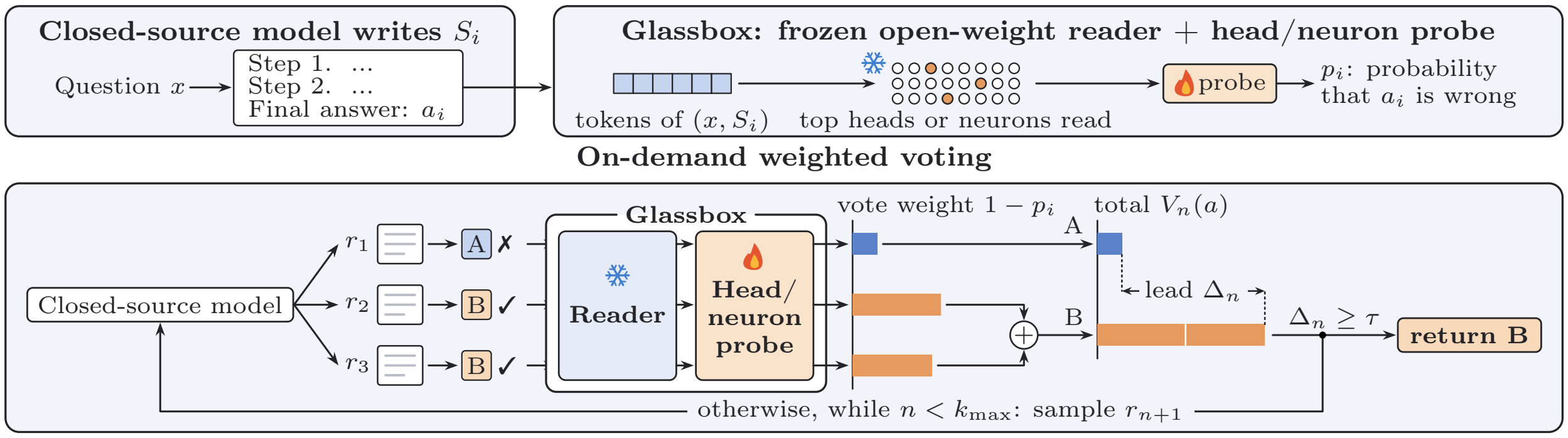

We use the probe's correctness estimates to guide which answer to select and whether to generate another solution. Each sampled solution contributes a \textbf{correctness-weighted vote} to its final answer. We then use the accumulated vote margin to determine whether to stop or continue sampling, up to a maximum budget of $k_{\max}$ solutions (\autoref{fig:tts-flow}).

\begin{figure}[htbp]
\centering
\includegraphics[width=.98\linewidth]{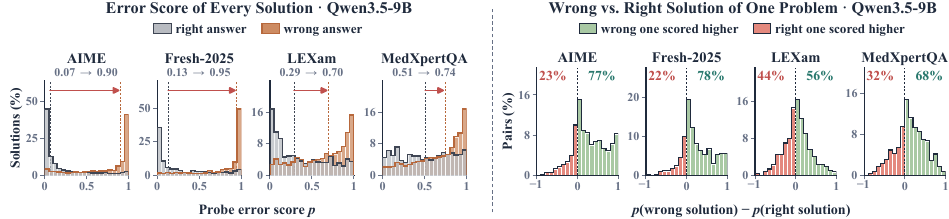}
\caption{\textbf{The probe tells right from wrong solutions of the same problem.} Left: error scores $p$ of DeepSeek solutions with right and wrong answers; arrows join the two medians. Right: the score of a wrong solution minus the score of a right solution to the same problem, over all such pairs.}
\label{fig:rq3-scores}
\end{figure}

\begin{figure}[htbp]
\centering
\includegraphics[width=.98\linewidth]{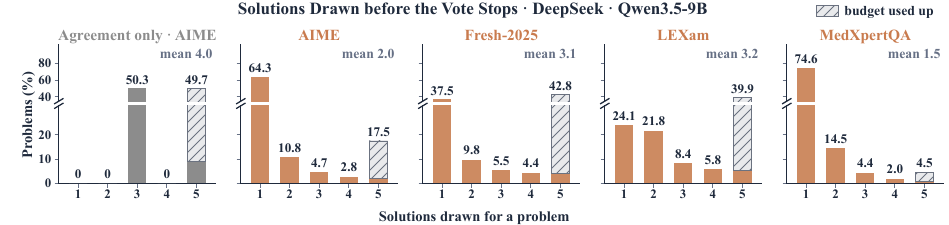}
\caption{\textbf{Most AIME problems stop after one solution.} Share of problems by the number of solutions, at the threshold where the probe-weighted vote first matches a five-solution majority vote. Grey: stopping on agreement alone draws at least three. Hatched: the budget of five ran out before the lead reached $\tau$.}
\label{fig:rq3-stops}
\end{figure}

\paragraph{Probe-weighted vote.}
For each sampled solution $S_i$, the frozen reader processes $u_i=(x,\allowbreak s_{i,1},\allowbreak\ldots,\allowbreak s_{i,m},\allowbreak a_i)$ with the problem $x$ and final answer $a_i$. We concatenate the outputs of the top-$K$ heads or the activations of the top-$N$ neurons at the last input token to form $\tilde{\mathbf z}_i$,
and then apply the logistic probe
$p_i=\sigma(\mathbf w^\top\tilde{\mathbf z}_i+b)$ (Eq.~\ref{eq:probe}).  
We fit $\mathbf w$ and $b$ on training solutions with label 1 for an incorrect final answer and 0 for a correct one. Thus $p_i$ estimates the probability that $a_i$ is wrong, and its vote receives weight $1-p_i$. After generating \(n\) solutions, we add the weights of all solutions that give the same answer \(a\):
$V_n(a)=\sum_{i\leq n:\,a_i=a}(1-p_i)$. 
We select the answer with the largest total weight, $\hat a_n=\arg\max_a V_n(a)$. 
If every solution has the same positive weight, the rule reduces to standard majority voting that selects the most frequent answer.

\paragraph{On-demand sampling.}
We sample more solutions when the leading answers have similar voting weights.
After $n$ solutions, we measure the gap between the leading answer $\hat a_n$ and the runner-up:
\begin{equation}
\label{eq:tts-stop}
\Delta_n=V_n(\hat a_n)-\max_{a\neq\hat a_n}V_n(a).
\end{equation}
If only one distinct answer has appeared, we set the second-ranked answer's weight to zero.
We stop and return $\hat a_n$ when $\Delta_n\ge\tau$;
otherwise, we continue sampling until $k_{\max}$ solutions have been generated (see \autoref{fig:tts-flow} and Algorithm~\ref{alg:tts} in Appendix~\ref{app:tts-alg}).
The threshold $\tau$ controls the trade-off between early stopping and additional sampling.

\subsection{Experimental Setup}

We independently sampled five DeepSeek-V4-Pro solutions per problem using the \hyperref[sec:rq1]{RQ1} prompts, with thinking disabled. We evaluated 933 AIME and 271 Fresh-2025 problems, plus 500 each from LEXam and MedXpertQA, yielding 11,020 solutions across 2,204 problems. For each frozen reader, we trained top-$K$ head and top-$N$ neuron probes using five-fold cross-validation, keeping all solutions to the same problem in the same fold. 
At fixed $k$, we compare majority voting and On-Demand Weighted Voting using the same $k$ solutions. 
We compare our method with two variants that replace probe weights with generator-stated confidence or prompted-reader scores, and with a baseline that stops based on agreement among sampled answers~\citep{aggarwal2023let}.
\autoref{tab:rq3-main} reports mean accuracy across matched budgets. Appendix~\ref{app:matched-voting} provides more details and additional results.

\subsection{Results and Analysis}

\paragraph{Probe weighting improves fixed-budget accuracy.}
On AIME, majority voting over three DeepSeek solutions achieves 69.5\% accuracy. Reweighting the same solutions with Qwen3.5-9B raises accuracy to 73.7\% with the head probe and 73.3\% with the neuron probe. The head probe also distinguishes competing solutions within a problem, assigning the higher error score to incorrect solution than correct solutions in 77\% of correct-incorrect pairs on AIME and 56\% on LEXam (\autoref{fig:rq3-scores}). Across four matched budgets, head-probe weighting beats majority voting by 4.3 points on AIME, 4.7 on Fresh-2025, 0.4 on LEXam, and 2.3 on MedXpertQA (\autoref{tab:rq3-main}).

\begin{table}[htbp]
\centering
\caption{DeepSeek answer accuracy (\%). Fixed-budget and on-demand rows average four matched budgets from 1.5 to 3 solutions per problem. Parentheses give gains in percentage points over majority voting at matched budgets (grey row). Darker green indicates a larger gain.}
\label{tab:rq3-main}
\tablefont
\definecolor{gbGain}{HTML}{2E776D}%
\newcommand{\gbMax}{40}%
\definecolor{gbGainText}{HTML}{23615A}%
\definecolor{gbBase}{HTML}{EEF0F2}%
\newcommand{\gbGainTop}{8.1}%
\newcommand{\gbG}[2]{%
  \pgfmathsetmacro{\gbPct}{#2/\gbGainTop*\gbMax}%
  \edef\gbCellColor{\noexpand\cellcolor{gbGain!\gbPct}}\gbCellColor
  #1\,{\scriptsize\textcolor{gbGainText}{(+#2)}}}
\newcommand{\gbSub}[1]{{\scriptsize #1}}
\newcommand{\gbSec}[1]{\multicolumn{7}{l}{\rule{0pt}{10.5pt}\textbf{#1}}}
\setlength{\aboverulesep}{0pt}
\setlength{\belowrulesep}{0pt}
\setlength{\tabcolsep}{3pt}
\renewcommand{\arraystretch}{1.22}
\begin{threeparttable}
\begin{tabularx}{\textwidth}{l*{6}{>{\centering\arraybackslash}X}}
\toprule[.8pt]
\multirow{2}{*}{\textbf{Method}}
 & \multicolumn{2}{c}{\rule{0pt}{10.5pt}\textbf{Qwen3-8B}} & \multicolumn{4}{c}{\textbf{Qwen3.5-9B}} \\[-1pt]
\cmidrule(lr){2-3}\cmidrule(lr){4-7}
 & \gbSub{AIME} & \gbSub{Fresh-2025} & \gbSub{AIME} & \gbSub{Fresh-2025} & \gbSub{LEXam} & \gbSub{MedXpertQA} \\[1pt]
\midrule[.5pt]
\gbSec{Reference points, at costs of 1 and 5} \\
One solution & 64.6 & 37.2 & 64.6 & 37.2 & 51.5 & 37.3 \\
Majority vote of five & 73.8 & 46.1 & 73.8 & 46.1 & 55.1 & 39.2 \\
\midrule[.5pt]
\gbSec{Fixed $k$ solutions} \\
\rowcolor{gbBase}Majority vote & 66.4 & 38.8 & 66.4 & 38.8 & 52.7 & 37.8 \\
Head-probe vote & \gbG{70.3}{3.9} & \gbG{\underline{42.5}}{3.7} & \gbG{70.7}{4.3} & \gbG{\underline{43.5}}{4.7} & \gbG{53.1}{0.4} & \gbG{\underline{40.1}}{2.3} \\
Neuron-probe vote & \gbG{69.6}{3.2} & \gbG{41.9}{3.1} & \gbG{70.5}{4.1} & \gbG{42.8}{4.0} & \gbG{53.4}{0.7} & \gbG{39.1}{1.3} \\
\midrule[.5pt]
\gbSec{On-demand sampling} \\
Agreement only & \gbG{69.8}{3.4} & \gbG{41.0}{2.2} & \gbG{69.8}{3.4} & \gbG{41.0}{2.2} & \gbG{\underline{53.8}}{1.1} & \gbG{38.6}{0.8} \\
Stated confidence & \gbG{70.9}{4.5} & \gbG{40.9}{2.1} & \gbG{70.9}{4.5} & \gbG{40.9}{2.1} & -- & -- \\
Reader as judge & \gbG{\underline{73.3}}{6.9} & \gbG{\textbf{43.0}}{4.2} & \gbG{73.4}{7.0} & \gbG{42.7}{3.9} & \gbG{52.9}{0.2} & \gbG{38.9}{1.1} \\
Head probe (ours) & \gbG{\textbf{73.8}}{7.4} & \gbG{41.5}{2.7} & \gbG{\textbf{74.5}}{8.1} & \gbG{43.2}{4.4} & \gbG{\underline{53.8}}{1.1} & \gbG{\textbf{40.3}}{2.5} \\
Neuron probe (ours) & \gbG{72.8}{6.4} & \gbG{41.4}{2.6} & \gbG{\underline{73.8}}{7.4} & \gbG{\textbf{43.7}}{4.9} & \gbG{\textbf{53.9}}{1.2} & \gbG{39.9}{2.1} \\
\bottomrule[.8pt]
\end{tabularx}%
\end{threeparttable}
\end{table}

\begin{figure}[t]
\centering
\captionsetup{justification=raggedright,singlelinecheck=false}
\begin{minipage}[b]{241.12bp}\includegraphics{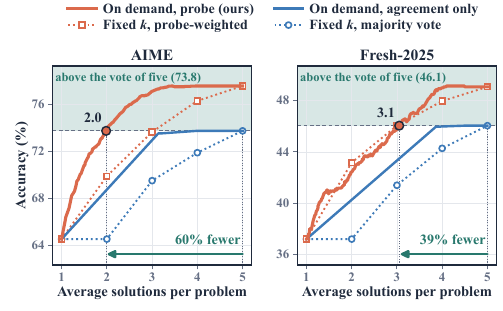}\end{minipage}\hfill
\begin{minipage}[b]{219.08bp}\includegraphics{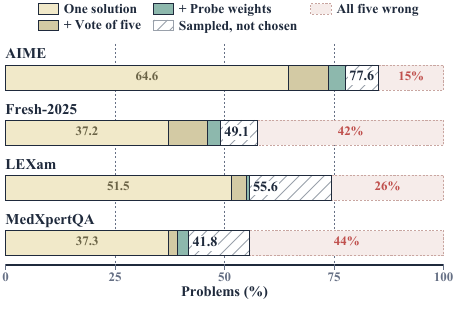}\end{minipage}\par\nointerlineskip
\begin{minipage}[t]{241.12bp}
\caption{\textbf{Adaptive voting on AIME and Fresh-2025.} Answer accuracy against mean number of DeepSeek solutions per problem with the Qwen3.5-9B head probe.}
\label{fig:rq3-curves}
\end{minipage}\hfill
\begin{minipage}[t]{219.08bp}
\caption{\textbf{What a vote over five solutions can still gain.} Accuracy with one solution, a five-solution majority vote, and the probe-weighted vote (number shown; Qwen3.5-9B reader). Hatched: a correct answer was sampled but not chosen. Dashed: all five are wrong.}
\label{fig:rq3-headroom}
\end{minipage}
\end{figure}

\paragraph{Adaptive voting matches a five-solution majority on AIME.}
With the Qwen3.5-9B head probe, sampling stops after the first solution on 64\% of AIME problems (\autoref{fig:rq3-stops}). The resulting vote matches the five-solution majority's 73.8\% accuracy with just two solutions per problem on average, a 60\% reduction (\autoref{fig:rq3-curves}). The neuron probe matches that accuracy with 57\% fewer solutions. Across the four matched budgets on AIME, adaptive voting averages 74.5\% accuracy with the head probe and 73.8\% with the neuron probe, compared with 69.8\% for agreement-only stopping and 70.7\% for fixed-budget head-probe voting (\autoref{tab:rq3-main}).

\paragraph{The benefit of stopping varies by dataset.}
On Fresh-2025, adaptive voting with the Qwen3.5-9B head probe reaches 43.2\% accuracy, above agreement-only stopping (41.0\%) and just below fixed-budget head-probe voting (43.5\%). On 42\% of Fresh-2025 problems, all five sampled answers are wrong, compared with 15\% on AIME (\autoref{fig:rq3-headroom}). On LEXam and MedXpertQA, the adaptive head probe's gains over agreement-only stopping do not reach significance. Across the six reader--dataset settings in \autoref{tab:rq3-main}, the head probe outperforms the prompted reader in five and the neuron probe in four, by up to 1.4 and 1.0 percentage points, respectively.

\begin{tkbox}
\tkhead{3}{Voting over samples}\textbf{Correctness signals from a frozen reader can guide which answers to trust and when to stop sampling, improving the accuracy–sampling trade-off.}
\end{tkbox}

\section{Conclusion}
Our results suggest that a model's internal representations can reveal information about answer correctness that is not fully captured by its explicit judgments. Glassbox makes this information accessible through simple linear probes, enabling a frozen open-weight reader to detect errors in another model's answers without accessing the generator's internal states. More importantly, these signals can guide answer selection and adaptive sampling, turning error detection into a practical tool for improving reasoning. We further find that even a few individual neurons can carry predictive signals that transfer across mathematical benchmarks. These findings point to a broader role for internal representations. Understanding what these signals capture, why they emerge, and when they generalize remains an important direction for future research.

\section*{Limitations}
Glassbox requires labeled solutions to train the probe, and transfer from AIME is weaker on law and medicine than on mathematics. The best single neuron's reported AUROC is optimistic because we chose the unit with the highest held-out score. A prefix may reveal the final answer before the designated answer step. The PRM's input limit also changes which solutions can be scored, so comparisons require matched coverage.

Fresh-2025 contains 271 integer-answer problems. We cannot rule out training-data overlap from collection dates alone. Our sampling experiments measure cost in generator solutions and require an additional reader forward pass per solution. End-to-end latency, monetary cost, and calibration of the predicted error probabilities remain unmeasured.

\FloatBarrier
\bibliographystyle{acl_natbib}
\bibliography{custom}

\clearpage

\appendix
\startcontents[gbappendix]
\section*{Appendix}
\subsection*{Contents}
\begingroup
\normalsize
\titlecontents{section}[1.6em]{\addvspace{4pt}\bfseries}
  {\contentslabel{1.6em}}{}{\hfill\contentspage}
\titlecontents{subsection}[3.5em]{}
  {\contentslabel{2em}}{}{\titlerule*[0.5em]{.}\contentspage}
\printcontents[gbappendix]{}{1}{\setcounter{tocdepth}{2}}
\endgroup
\par\medskip

\section{Related Work}
\label{sec:related}

\subsection{Correctness Signals in Model Representations}
Studies of internal representations examine whether model activations encode information about answer correctness.
Related work elicits answer confidence~\citep{kadavath2022} and improves truthfulness by modifying attention-head activations~\citep{li2023}.
RealControlBench evaluates how precisely interpretability methods can control the behavior of LLMs and agents~\citep{cai2026realcontrolbench}.
Probes can classify statements as true or false using activations from intermediate model layers~\citep{azaria-mitchell-2023-internal}, or recover correct answers on logical tasks from the token representation immediately before the answer label is generated~\citep{yan-etal-2026-wrong}.
Layer-wise probing also shows that more complex concepts generally become decodable in deeper layers~\citep{jin2025exploring}.
Other studies examine how massive values in self-attention help LLMs use contextual knowledge~\citep{jin2025massive} and how to distinguish memory from reasoning~\citep{jin2025disentangling}.
For reasoning verification, \citet{zhang2025reasoning} use the generator's last-layer activations to assess intermediate answers and guide early stopping, while \citet{zhuang-etal-2026-one} read its key--value cache through a learned token and gated low-rank adapters.
Glassbox applies probing to a separate frozen reader rather than the generator, using individual neurons and attention heads for detection.

A high AUROC for a single neuron leaves open what that neuron represents and whether the model relies on it.
SAGE tests candidate explanations of sparse autoencoder features against observed activations~\citep{han2026sage}.
At the circuit level, \citet{chen2026all} found that structurally distinct circuits could support the same task.

\subsection{External readers and verification.}
Prior work verifies outputs using internal representations or attribution graphs~\citep{sriramanan2024llmcheck,liang-etal-2026-reasoning,zhao2026verifying}.
Training methods use outcome or process supervision~\citep{qwen2025,kim2026correct}, encourage self-verification and confidence reporting~\citep{zhang2026incentivizing,sun2026refine}.
Other studies examine reasoning quality and verifier robustness~\citep{pathak2026frs,huang-etal-2026-accuracy}.
Input difficulty can also affect the features available to a verifier. \citet{jin2026farther} found that final hidden states were sparser on average on harder datasets.
Glassbox compares neuron, head, and residual probes in a frozen external reader and tests transfer with a few selected neurons.
Unlike methods that fine-tune models for self-verification or use step-level supervision, Glassbox trains only linear probes using final-answer labels.

\subsection{Selecting Solutions and Allocating Samples}
Self-consistency selects the most frequent sampled answer~\citep{wang2023selfconsistency}, while adaptive consistency stops once further sampling is unlikely to change the leading answer~\citep{aggarwal2023let}.
Scores derived from internal representations are also used to rerank solutions~\citep{liang-etal-2026-reasoning} or to weight votes and prune parallel reasoning traces~\citep{zhuang-etal-2026-one}.
Glassbox uses a separate reader's correctness scores both to weight votes over closed-model solutions and to decide whether to sample another complete solution.

\section{Data and Evaluation Protocol}
\label{app:gb-data}
\subsection{Benchmarks and Outcome Labels}
Table~\ref{tab:datasets} lists the five benchmarks on which we score GPT-5.1 solutions. Each solution has one label, $y=1$ if the final answer is wrong and $y=0$ if it is correct. Every prefix of a solution inherits its final-answer label. The prefix experiments therefore measure how early the reader can predict the outcome of the full solution.

\subsection{Sampling and Problem-Level Splits}
For the voting experiments in Section~\ref{sec:rq3}, we use five independently sampled DeepSeek-V4-Pro solutions per problem with thinking mode disabled. The evaluation covers 933 AIME problems, 271 Fresh-2025 problems, and 500 problems each from LEXam and MedXpertQA. The five solutions to a problem stay in the same cross-validation fold. The reader and probe architectures carry over from error detection; the voting experiment fits both probes on DeepSeek solutions from the training folds. The neuron probe's $N$ is chosen by the same inner search among 20, 128, 512, 2{,}560, and 5{,}120.

\subsection{Building the DeepSeek Multi-Sample Set}
\label{app:gb-deepseek}
The set holds 11,020 solutions, five for each of 2,204 problems (Table~\ref{tab:deepseek-set}).

\paragraph{Problems.}
AIME and Fresh-2025 use the same problems as the GPT-5.1 runs. LEXam has 1,847 exam questions, and one question can appear as several multiple-choice items. We drew 500 questions at random and kept one item from each. For MedXpertQA we drew 500 of the 2,450 problems at random. Both draws used seed 0.

\paragraph{Generation.}
We called DeepSeek-V4-Pro five separate times per problem, with thinking disabled and the default temperature. Each call saw only the system prompt and the problem, never an earlier solution. The system prompts are those of the GPT-5.1 runs. They ask for numbered steps and a last line that gives the answer in a box.

\paragraph{Grading.}
For the two math sets, we checked the boxed answer against the reference with Math-Verify. For law and medicine, we read the option from the last line and required an exact match. A solution with no readable answer counts as wrong. This applies to 53 of the 5,000 law and medicine solutions and to none of the math solutions. We removed no solution.

\begin{table}[H]
\centering
\caption{The DeepSeek multi-sample set. Prob.: problems. Sol.: solutions. Acc.: accuracy of a single solution. All wrong: problems with five wrong solutions. Mixed: problems with right and wrong solutions.}
\label{tab:deepseek-set}
\small
\setlength{\tabcolsep}{3.5pt}
\begin{tabular}{@{}lrrrrr@{}}
\toprule
\textbf{Dataset} & \textbf{Prob.} & \textbf{Sol.} & \textbf{Acc.} & \textbf{All wrong} & \textbf{Mixed} \\
\midrule
AIME & 933 & 4,665 & 64.6\% & 14.8\% & 43.7\% \\
Fresh-2025 & 271 & 1,355 & 37.2\% & 42.4\% & 41.0\% \\
LEXam & 500 & 2,500 & 51.5\% & 25.6\% & 44.4\% \\
MedXpertQA & 500 & 2,500 & 37.3\% & 44.2\% & 35.8\% \\
\midrule
Total & 2,204 & 11,020 & & & \\
\bottomrule
\end{tabular}
\end{table}

\section{Activation Extraction and Probe Training}
\label{app:gb-probes}
\subsection{Token Positions and Readouts}
The frozen reader processes the question followed by the available solution text. At the last visible token, we read either an attention-head vector before the output projection or one gated MLP activation before the down projection. In Llama-3.1-8B-Instruct, one attention head contributes 128 scalar inputs. The 20-head probe and the 2,560-neuron probe 
therefore have the same input dimension.

\begin{figure}[htbp]
\centering
\includegraphics[width=.60\linewidth,height=.3\textheight,keepaspectratio]{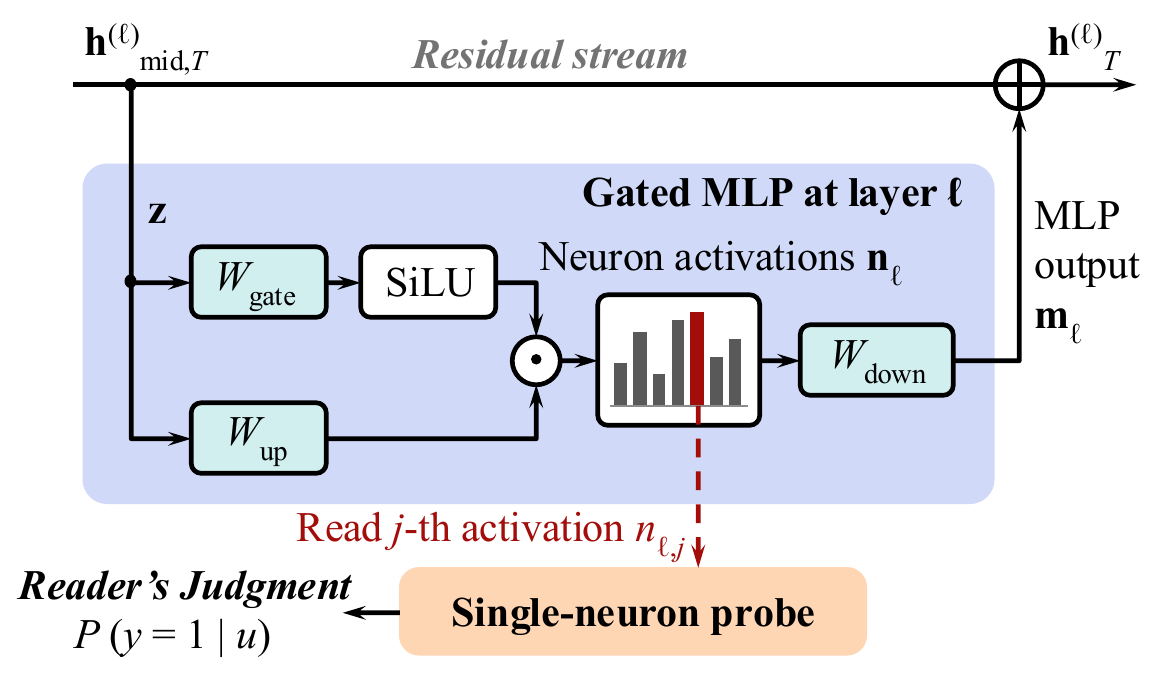}
\caption{\textbf{Single-neuron probing.}
At the final input token, we extract the neuron activation
$n_{\ell,j}$ before the MLP down projection and feed it to a linear probe.}
\label{fig:mlp-neuron-readout}
\end{figure}

\subsection{Probe Training and Unit Selection}
The probe fits an $\ell_2$-regularized logistic regression to standardized activations. For the variable-size probes in Table~\ref{tab:indomain}, an inner five-fold search on the training questions selects the number of heads or neurons by mean validation AUROC. We then rank units again on the outer training questions, fit the probe for the selected number of units, and score the held-out questions. We pool the out-of-fold scores to compute AUROC for each dataset. Appendix~\ref{app:gb-units} describes the separate selection procedure for the single-neuron result.

\section{Detecting Incorrect Answers (RQ1)}
\label{app:gb-detection}
\subsection{Answer Visibility}
In the pre-answer condition, the reader sees the question and the steps preceding the final-answer step. The with-answer condition adds that step. Earlier steps can already mention the proposed answer. Figure~\ref{fig:early-warning} varies the amount of visible text while keeping the outcome label fixed.

\subsection{Readers, Benchmarks, and Baseline Scores}\label{app:gb-extra-verification}

The readers are Llama-3.1-8B-Instruct, Qwen3-8B, Qwen3.5-9B, and Gemma~4 E4B. For Qwen3.5-9B, the head readout includes value heads from Gated DeltaNet layers. We evaluate on AIME~\citep{zhang2025aime}, Fresh-2025, Omni-MATH~\citep{gao2024}, LEXam~\citep{fan2026lexam}, and MedXpertQA~\citep{zuo2025medxpertqa}. Fresh-2025 contains 2025--26 contest problems from MathArena~\citep{balunovic2026matharena} and BeyondAIME~\citep{bytedance2025beyondaime}.

For the likelihood baseline, we average Llama token negative log-likelihood within each step and then across steps. The prompted judge scores a solution by the probability of answering \texttt{No} when asked whether its final answer is correct. Debate uses three Gemma agents and two rounds~\citep{du2024improving}. Debate improves over the single Gemma judge on four datasets but drops from 0.630 to 0.551 on LEXam. Qwen2.5-Math-PRM-7B~\citep{qwen2025} accepts up to 4,096 tokens. This limit retains 831/933 AIME, 250/271 Fresh-2025, 900/1,000 Omni-MATH, 4,668/4,696 LEXam, and 2,450/2,450 MedXpertQA examples. Table~\ref{tab:indomain} marks subset scores with $\dagger$. Comparisons with full-coverage probe results therefore involve different sets of examples. On this subset, minimum-step reward scores higher on Fresh-2025, and final-step reward scores higher on AIME and Omni-MATH.

\paragraph{Probe configuration and selection.}
The residual readout uses a fixed layer. The inner search considers 5, 10, 20, 50, 100, or all heads, or 20, 128, 512, 2,560, 5,120, 10,240, 20,480, or all neurons. Each inner fold ranks units and fits the probe on its training questions. We select the count with the highest mean validation AUROC, then rerank units and refit the probe on the full outer training split. We treat incorrect final answers as positive. Across the four readers, mean AUROC ranges from 0.764 to 0.798 for residuals, 0.768 to 0.824 for heads, and 0.765 to 0.816 for neurons.

\begin{figure}[htbp]
\centering
\includegraphics[width=.6\linewidth,height=.37\textheight,keepaspectratio]{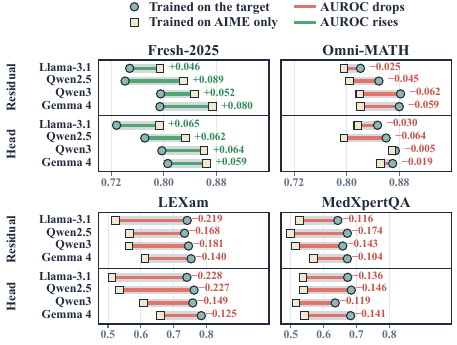}
\caption{\textbf{Training on AIME against training on the target dataset.} Each row is one reader. Circles: probe trained on the target dataset (Table~\ref{tab:indomain}). Squares: probe trained on AIME only (Table~\ref{tab:ood}). Numbers give the change in AUROC from circle to square.}
\label{fig:ood-dumbbell}
\end{figure}

\paragraph{Transfer from AIME.}
Figure~\ref{fig:ood-dumbbell} sets each AIME-trained probe of Table~\ref{tab:ood} against the probe trained on the target dataset (Table~\ref{tab:indomain}). AUROC rises on Fresh-2025, falls by at most 0.064 on Omni-MATH, and falls by 0.104 to 0.228 on LEXam and MedXpertQA. Fresh-2025 has 271 problems and AIME has 933.

\section{Heads, Neurons, and Transfer (RQ2)}
\label{app:gb-units}

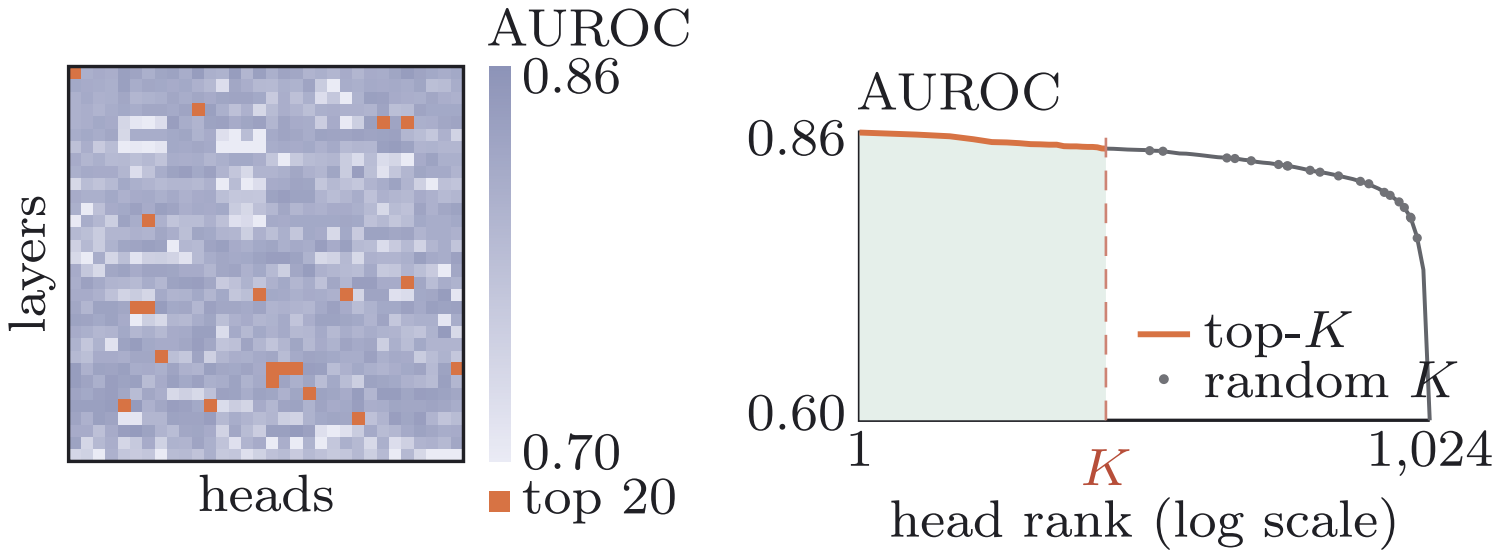
\begin{figure}[tbp]
\centering
\begingroup
\definecolor{gbInk}{HTML}{202025}%
\definecolor{gbSub}{HTML}{41434A}%
\definecolor{gbSage}{HTML}{DCEAE3}%
\definecolor{gbAcc}{HTML}{B74E39}%
\definecolor{gbTop}{HTML}{D77344}%
\definecolor{gbLow}{HTML}{F2F2FA}
\definecolor{gbHigh}{HTML}{555F93}
\tikzset{gbsub/.style={font=\rmfamily\scriptsize,inner sep=1pt},
  gbwire/.style={draw=gbInk,line width=.5pt}}
\resizebox{.6\linewidth}{!}{%
\begin{tikzpicture}[font=\rmfamily\scriptsize,text=gbInk]
\begin{scope}[xshift=-.35cm]
\foreach \l/\vals in {
  0/{19,22,5,44,30,27,30,5,37,38,32,45,28,30,13,22,33,37,27,38,33,28,30,39,24,38,5,39,18,5,5,5},
  1/{54,19,39,46,19,28,48,22,43,42,53,45,32,12,42,48,5,46,5,43,5,29,45,39,17,45,14,23,42,44,39,51},
  2/{48,48,34,48,57,59,54,42,36,51,52,48,21,51,37,25,56,56,59,55,13,5,12,26,49,37,40,49,54,51,47,48},
  3/{53,44,56,53,9,9,41,41,54,53,53,57,39,47,42,37,41,24,21,43,50,52,51,64,33,42,57,52,57,42,31,37},
  4/{56,56,56,58,59,59,44,51,57,55,50,60,15,25,20,48,40,53,54,43,53,48,50,57,46,47,52,51,51,53,51,47},
  5/{53,50,55,57,51,37,51,46,17,23,17,33,55,54,47,54,52,44,52,62,54,52,48,58,41,58,58,52,57,56,54,51},
  6/{58,53,45,57,54,56,37,48,56,50,55,45,47,54,43,49,60,53,45,52,36,50,36,24,54,52,50,44,41,37,56,41},
  7/{58,44,54,53,56,47,48,45,53,44,42,56,51,50,53,48,59,59,59,57,56,36,44,50,45,42,46,50,53,38,54,59},
  8/{39,35,48,48,46,51,51,59,35,29,53,23,41,46,45,49,51,37,49,53,52,50,47,47,55,45,49,48,26,36,43,29},
  9/{43,30,43,11,54,58,50,48,48,51,57,51,31,34,53,41,31,41,52,39,48,43,53,49,51,24,45,36,50,42,42,42},
  10/{48,45,40,42,50,40,45,39,48,49,56,56,15,49,39,50,44,49,39,40,49,39,47,42,47,43,42,35,31,43,59,17},
  11/{54,53,50,54,48,5,24,17,41,39,47,52,35,44,48,41,43,49,31,46,54,54,52,50,42,53,29,42,45,45,8,47},
  12/{51,41,54,54,51,63,60,58,50,51,40,55,51,51,49,53,42,44,42,40,49,55,48,36,43,50,50,55,49,56,54,55},
  13/{48,48,44,33,21,26,19,49,42,43,50,41,50,30,35,60,50,49,45,48,47,44,60,20,53,53,12,15,50,51,58,8},
  14/{46,55,49,42,41,38,47,40,54,56,57,51,27,33,43,31,44,50,41,47,33,51,41,57,57,48,48,59,51,36,47,43},
  15/{48,29,17,51,54,48,53,53,52,48,48,41,51,53,44,50,38,24,51,58,44,41,38,36,49,28,30,42,35,27,5,51},
  16/{17,5,47,19,35,10,23,24,21,11,38,47,51,49,50,54,57,57,54,43,17,21,39,17,44,42,42,45,56,49,47,55},
  17/{23,39,26,43,52,53,56,54,5,40,38,53,56,48,45,50,52,45,49,47,57,48,56,38,36,15,27,38,21,41,47,31},
  18/{39,35,26,41,41,44,42,51,46,35,52,50,42,41,24,44,35,45,30,50,48,17,50,27,54,54,51,53,42,47,47,44},
  19/{6,47,40,24,54,47,63,44,31,36,36,44,34,12,16,5,49,48,50,50,50,50,51,50,33,39,30,36,50,47,47,50},
  20/{45,5,34,48,50,55,48,56,53,46,49,48,50,26,18,34,40,51,41,46,44,48,48,45,38,17,37,33,53,44,51,54},
  21/{48,45,45,50,44,48,49,45,49,44,48,49,35,29,30,29,54,57,54,54,42,36,41,47,33,44,41,39,48,44,38,41},
  22/{18,36,32,38,50,45,42,38,41,41,39,44,5,37,5,14,48,49,53,52,30,39,33,29,42,47,54,42,23,5,34,31},
  23/{45,49,48,48,41,14,32,47,54,57,50,55,42,30,17,42,42,45,51,44,41,52,26,57,35,11,30,41,52,49,49,42},
  24/{48,41,45,38,39,35,39,32,47,46,47,41,45,50,50,46,30,5,28,37,39,41,26,15,36,15,19,5,48,54,45,45},
  25/{34,46,27,36,5,7,5,9,50,49,51,49,5,5,5,5,47,49,48,50,44,49,38,41,40,56,58,54,42,43,41,41},
  26/{47,50,47,51,18,47,47,47,50,52,43,48,13,5,36,5,49,53,51,47,54,53,53,55,53,54,55,41,36,29,44,21},
  27/{44,46,50,48,19,8,5,14,57,47,42,54,55,48,52,55,41,53,48,47,25,48,6,24,56,60,53,60,45,46,51,53},
  28/{44,46,42,47,50,47,51,51,49,53,59,56,45,34,44,18,37,46,42,35,45,46,44,44,42,53,35,37,53,50,50,50},
  29/{44,49,44,45,51,41,43,45,51,47,51,48,52,53,53,50,27,46,34,45,14,29,5,43,56,55,48,46,45,51,46,44},
  30/{50,48,47,45,56,47,51,50,48,50,44,39,14,51,46,39,38,45,43,53,26,5,47,45,49,48,49,47,52,35,37,47},
  31/{59,45,48,46,56,53,45,52,54,47,58,45,43,58,41,56,45,53,51,42,45,41,48,41,48,47,52,58,53,50,47,50}} {
  \foreach \v [count=\h from 0] in \vals \fill[gbHigh!\v!gbLow] ({3.970+\h*0.066},{-6.270+\l*0.066}) rectangle ++(0.066,0.066);
}
\foreach \l/\h in {3/23, 19/6, 12/5, 5/19, 13/15, 13/22, 6/16, 12/6, 4/11, 27/25, 27/27, 8/7, 7/18, 31/0, 7/31, 4/4, 7/17, 28/10, 7/16, 14/27} \fill[gbTop] ({3.970+\h*0.066},{-6.270+\l*0.066}) rectangle ++(0.066,0.066);
\draw[draw=gbInk,line width=.52pt] (3.970,-6.270) rectangle ++(2.112,2.112);
\node[gbsub, anchor=north] at (5.026,-6.270-0.03) {heads};
\node[gbsub, rotate=90, anchor=south] at (3.970-0.03,-5.214) {layers};
\shade[bottom color=gbHigh!5!gbLow, top color=gbHigh!65!gbLow] (6.222,-6.270) rectangle ++(0.11,2.112);
\node[gbsub, anchor=west] at (6.222+0.13,-6.270+0.05) {0.70};
\node[gbsub, anchor=west] at (6.222+0.13,-6.270+2.112-0.05) {0.86};
\node[gbsub, anchor=south west] at (6.222-0.06,-6.270+2.112+0.07) {AUROC};
\fill[gbTop] (6.222,-6.270-0.27) rectangle ++(0.11,0.11);
\node[gbsub, anchor=west] at (6.222+0.13,-6.270-0.215) {top 20};

\end{scope}
\draw[gbwire] (7.850,-4.500) -- (7.850,-6.050) -- (10.900,-6.050);
\fill[gbSage!75] (7.850,-6.050) -- (7.850,-4.511) -- (8.155,-4.522) -- (8.333,-4.531) -- (8.460,-4.547) -- (8.558,-4.562) -- (8.638,-4.564) -- (8.706,-4.568) -- (8.765,-4.573) -- (8.817,-4.574) -- (8.863,-4.576) -- (8.905,-4.576) -- (8.943,-4.584) -- (8.979,-4.585) -- (9.011,-4.585) -- (9.042,-4.587) -- (9.070,-4.588) -- (9.097,-4.588) -- (9.122,-4.590) -- (9.146,-4.596) -- (9.168,-4.597) -- (9.168,-6.050) -- cycle;
\draw[gbSub!82, line width=0.6pt, line join=round] (7.850,-4.511) -- (8.155,-4.522) -- (8.333,-4.531) -- (8.460,-4.547) -- (8.558,-4.562) -- (8.638,-4.564) -- (8.706,-4.568) -- (8.765,-4.573) -- (8.817,-4.574) -- (8.863,-4.576) -- (8.905,-4.576) -- (8.943,-4.584) -- (8.979,-4.585) -- (9.011,-4.585) -- (9.042,-4.587) -- (9.070,-4.588) -- (9.097,-4.588) -- (9.122,-4.590) -- (9.146,-4.596) -- (9.168,-4.597) -- (9.210,-4.598) -- (9.248,-4.600) -- (9.284,-4.602) -- (9.316,-4.603) -- (9.347,-4.604) -- (9.389,-4.605) -- (9.414,-4.608) -- (9.451,-4.609) -- (9.495,-4.614) -- (9.525,-4.618) -- (9.562,-4.623) -- (9.597,-4.624) -- (9.629,-4.627) -- (9.666,-4.631) -- (9.700,-4.635) -- (9.732,-4.639) -- (9.767,-4.643) -- (9.800,-4.645) -- (9.835,-4.649) -- (9.867,-4.651) -- (9.906,-4.657) -- (9.938,-4.660) -- (9.975,-4.668) -- (10.008,-4.672) -- (10.043,-4.675) -- (10.075,-4.680) -- (10.110,-4.684) -- (10.145,-4.690) -- (10.179,-4.696) -- (10.213,-4.703) -- (10.249,-4.711) -- (10.283,-4.718) -- (10.317,-4.723) -- (10.351,-4.729) -- (10.385,-4.736) -- (10.420,-4.744) -- (10.454,-4.752) -- (10.489,-4.760) -- (10.522,-4.770) -- (10.556,-4.781) -- (10.592,-4.796) -- (10.626,-4.811) -- (10.660,-4.831) -- (10.694,-4.851) -- (10.728,-4.876) -- (10.762,-4.910) -- (10.797,-4.964) -- (10.831,-5.066) -- (10.866,-5.245) -- (10.900,-6.050);
\draw[gbTop, line width=0.9pt, line join=round] (7.850,-4.511) -- (8.155,-4.522) -- (8.333,-4.531) -- (8.460,-4.547) -- (8.558,-4.562) -- (8.638,-4.564) -- (8.706,-4.568) -- (8.765,-4.573) -- (8.817,-4.574) -- (8.863,-4.576) -- (8.905,-4.576) -- (8.943,-4.584) -- (8.979,-4.585) -- (9.011,-4.585) -- (9.042,-4.587) -- (9.070,-4.588) -- (9.097,-4.588) -- (9.122,-4.590) -- (9.146,-4.596) -- (9.168,-4.597);
\draw[gbAcc!70, densely dashed, line width=0.4pt] (9.168,-6.050) -- (9.168,-4.500);
\fill[gbSub!75] (9.402,-4.608) circle (0.7pt);
\fill[gbSub!75] (9.473,-4.611) circle (0.7pt);
\fill[gbSub!75] (9.815,-4.647) circle (0.7pt);
\fill[gbSub!75] (9.858,-4.650) circle (0.7pt);
\fill[gbSub!75] (9.945,-4.662) circle (0.7pt);
\fill[gbSub!75] (10.091,-4.682) circle (0.7pt);
\fill[gbSub!75] (10.137,-4.689) circle (0.7pt);
\fill[gbSub!75] (10.142,-4.690) circle (0.7pt);
\fill[gbSub!75] (10.260,-4.713) circle (0.7pt);
\fill[gbSub!75] (10.313,-4.723) circle (0.7pt);
\fill[gbSub!75] (10.412,-4.743) circle (0.7pt);
\fill[gbSub!75] (10.529,-4.772) circle (0.7pt);
\fill[gbSub!75] (10.574,-4.785) circle (0.7pt);
\fill[gbSub!75] (10.657,-4.831) circle (0.7pt);
\fill[gbSub!75] (10.688,-4.847) circle (0.7pt);
\fill[gbSub!75] (10.736,-4.882) circle (0.7pt);
\fill[gbSub!75] (10.764,-4.912) circle (0.7pt);
\fill[gbSub!75] (10.797,-4.964) circle (0.7pt);
\fill[gbSub!75] (10.800,-4.969) circle (0.7pt);
\fill[gbSub!75] (10.833,-5.075) circle (0.7pt);
\node[gbsub, anchor=north] at (7.850,-6.050-0.02) {1};
\node[text=gbAcc, anchor=north, font=\rmfamily\scriptsize] at (9.168,-6.050-0.02) {$K$};
\node[gbsub, anchor=north] at (10.900,-6.050-0.02) {1,024};
\node[gbsub, anchor=north] at (9.375,-6.050-0.37) {head rank (log scale)};
\node[gbsub, anchor=east] at (7.850-0.03,-6.050+0.04) {0.60};
\node[gbsub, anchor=east] at (7.850-0.03,-4.500-0.04) {0.86};
\node[gbsub, anchor=south west] at (7.850-0.06,-4.500+0.07) {AUROC};
\draw[gbTop, line width=0.9pt] (9.338,-5.590) -- ++(0.28,0);
\node[gbsub, anchor=west] at (9.338+0.31,-5.590) {top-$K$};
\fill[gbSub!75] (9.338+0.14,-5.590-0.24) circle (0.75pt);
\node[gbsub, anchor=west] at (9.338+0.31,-5.590-0.24) {random $K$};
\end{tikzpicture}}
\endgroup
\caption{Single-head probe AUROC for Llama-3.1-8B-Instruct on AIME. Left: each cell represents one attention head, with the top 20 shown in orange. Right: the same heads ranked by AUROC. The highlighted segment marks the top 20, and dots mark 20 randomly selected heads.}
\label{fig:gb-aime-head-rank}
\end{figure}

\subsection{Single-Neuron Prediction and Five-Neuron Transfer}
Among the Llama-3.1-8B-Instruct neurons screened on AIME, the largest observed single-neuron AUROC was 0.783. The held-out scores used to report this maximum also determined which neuron was reported, so the estimate is optimistic for new AIME problems. The transfer experiment fixes the five AIME-selected neurons and their probe before applying it to Omni-MATH. The five-neuron probe reaches 0.765 AUROC there, compared with 0.797 for the full layer-16 residual probe. The within-dataset residual reference in Figure~\ref{fig:rq2-llama} uses layer 20. These scores establish that a small readout can predict correctness even when other units contain related information.

\subsection{Matched Readouts, Lexical Controls, and Interventions}\label{app:gb-extra-controls}

The matched comparisons use 2,000 paired bootstrap resamples of questions. Within datasets, the Llama residual baseline reads layer 20. Qwen uses layers 32, 12, 24, 36, and 24 for AIME, Fresh-2025, Omni-MATH, LEXam, and MedXpertQA, respectively. Selection across layers gives individual heads and neurons a wider search than a single-layer residual baseline. Cumulative attention or MLP outputs approach the Qwen residual baseline. Neither concatenating layers nor using PCA or ICA features gives a consistent gain.

\paragraph{Lexical controls.}
Head probes exceed TF--IDF on four datasets, while question-only TF--IDF matches them on LEXam. In the separate DeepSeek-V4 analysis, five solutions per problem on AIME and Fresh-2025 allow us to center scores within each problem. The heads still exceed solution-based TF--IDF after centering. 
Blocking attention to solution tokens reduces predictive performance, although the knockout results fall short of the full set of prespecified criteria. An untrained Jacobian vocabulary lens performs near chance.

\paragraph{Interventions.}
On edited ProcessBench solutions~\citep{zheng2025processbench}, MLP patches recover most verdict changes at the edited token, and attention patches have larger effects later. MLP patches respond to both factual and arithmetic edits. The fact-recall control separates the two components more clearly in Llama than in Qwen.

\subsection{Reading Partial Solutions}

Each prefix receives the completed solution's outcome label. In the 20-head Fresh-2025 experiment (Figure~\ref{fig:early-warning}), the length-only control stays near chance at the last prefix before the final-answer step. Including that step improves discrimination. A separate experiment compares five selected heads with a fold-selected residual baseline at the same prefix. Across four readers, the mean head advantage is significant in all three seeds on AIME and most seeds on Fresh-2025. The AIME advantage persists after post-hoc tuning of residual-probe regularization.

\section{Accuracy and Sampling Cost (RQ3)}
\label{app:gb-voting}
\subsection{Pseudocode}
\label{app:tts-alg}
Algorithm~\ref{alg:tts} gives the full loop of Section~\ref{sec:rq3}.

\begingroup
\definecolor{algInk}{HTML}{28786D}
\definecolor{algFill}{HTML}{F1F7F6}
\floatstyle{plaintop}\restylefloat{algorithm}
\algrenewcommand\algorithmicrequire{\textbf{Input:}}
\algrenewcommand\algorithmicensure{\textbf{Output:}}
\algrenewcommand\alglinenumber[1]{{\scriptsize\color{algInk!70}#1}}
\algrenewcommand{\algorithmiccomment}[1]{\hfill{\color{algInk}\(\triangleright\)\ \textit{#1}}}
\newcommand{\algGuide}{\makebox[0pt][l]{\hspace*{-\algorithmicindent}\hspace*{0.3em}{\color{algInk!35}\vrule height\ht\strutbox depth\dp\strutbox width 0.6pt}}}
\algrenewcommand\algorithmicif{\algGuide\textbf{if}}
\algrenewcommand\algorithmicindent{1.0em}
\begin{algorithm}[h]
\caption{\textbf{On-demand weighted voting.}}
\label{alg:tts}
\vspace{-7pt}
\begin{tcolorbox}[colback=algFill, colframe=algFill, boxrule=0pt, arc=5pt, left=4pt, right=4pt, top=4pt, bottom=4pt, boxsep=0pt]
\small\renewcommand{\baselinestretch}{1.12}\selectfont
\begin{algorithmic}[1]
\Require problem $x$, threshold $\tau$, budget $k_{\max}$
\Ensure answer $\hat a_n$ after $n$ solutions
\State $V_0(a)\gets0$ for all $a$
\For{$n=1,\ldots,k_{\max}$}
  \State \algGuide$S_n\gets\textsc{Generate}(x)$ \Comment{one new solution}
  \State \algGuide$a_n\gets\textsc{Answer}(S_n)$
  \State \algGuide$p_n\gets\textsc{Probe}(x,S_n)$ \Comment{estimated answer error}
  \State \algGuide$V_n(a)\gets V_{n-1}(a)+(1-p_n)\mathbf{1}[a=a_n]$ \Comment{Update vote total}
  \State \algGuide$\hat a_n\gets\arg\max_a V_n(a)$
  \State \algGuide$\Delta_n\gets V_n(\hat a_n)-\max_{a\neq\hat a_n}V_n(a)$ \Comment{Eq.~\ref*{eq:tts-stop}}
  \If{$\Delta_n\ge\tau$ \textbf{or} $n=k_{\max}$} \Return $\hat a_n$ \EndIf
\EndFor
\end{algorithmic}
\end{tcolorbox}
\end{algorithm}
\endgroup

\subsection{Evaluation at Matched Budgets}
\label{app:matched-voting}
We replayed each problem's five solutions in five cyclic orders and varied the threshold to trace accuracy against mean cost. For each paired comparison, we computed a 95\% bootstrap interval from 2{,}000 resamples of problems, keeping a problem's solutions together. These results use one seed. With Qwen3-8B on AIME, the adaptive probe matched the five-solution vote with 58\% fewer solutions (52\% with the neuron probe). Choosing $\tau$ on training folds yielded the same accuracy on AIME.

\paragraph{Alternative confidence scores.}
With Qwen3.5-9B on AIME, the adaptive probe outperformed the prompted-reader vote (74.5\% vs.\ 73.4\%), with a paired interval excluding zero. The same comparison favored the prompted reader on Fresh-2025 with Qwen3-8B (43.0\% vs.\ 41.5\%). The neuron probe was slightly ahead of the prompted reader with Qwen3.5-9B on AIME (73.8\% vs.\ 73.4\%), with a paired interval that includes zero. Generator-stated confidence, collected only for the two math datasets, yielded 70.9\% on AIME.

\paragraph{Additional generators.}
On Fresh-2025 solutions from GLM and Claude Sonnet~5.5, agreement-only stopping improved on fixed-budget majority voting by 7.4 and 2.2 percentage points, respectively. The adaptive probe gained a further 2.0 and 0.7 points over agreement-only stopping, respectively. Neither incremental gain reached significance. With the neuron probe the gains were 2.2 and 1.2 points, and the paired interval excludes zero only for GLM.

\subsection{Stopping at a Vote Margin}
After each solution we compare the two largest accumulated vote weights, using zero as the runner-up weight if only one answer has appeared. When the lead reaches $\tau$, the procedure returns the current leader. At the five-solution budget it returns the leader regardless of the margin. Further samples could reverse an early decision, so we evaluate the accuracy of the answer actually returned at each sampling cost.

\end{document}